\documentclass[10pt,twocolumn,letterpaper]{article}

\usepackage[pagenumbers]{cvpr} 

\usepackage{cuted} 

\usepackage{currfile} 

\usepackage{caption} 

\usepackage{colortbl} 
\usepackage{multirow} 
\usepackage{pifont}   
\usepackage{tabularx} 

\usepackage{chapterbib} 
\usepackage{algorithm}
\usepackage{algpseudocode}
\usepackage{placeins}

\newcommand{\promptlabel}[1]{\par\smallskip\noindent{\footnotesize\bfseries #1}\par\nobreak}
\newcommand{\promptbox}[1]{%
  \par\noindent\fbox{\parbox{\dimexpr\linewidth-2\fboxsep-2\fboxrule\relax}{%
    \raggedright\scriptsize #1}}\par}

\definecolor{cvprblue}{rgb}{0.21,0.49,0.74}
\usepackage[pagebackref,breaklinks,colorlinks,allcolors=cvprblue]{hyperref}

\title{Upshot: Measuring and Repairing Action Consequences in Game World Models}

\author{
Xi He$^{1,3,*}$ \qquad Feiyu Du$^{2}$ \qquad Yapeng Tian$^{2}$\\
{\small $^{1}$Department of Physics, $^{2}$Department of Computer Science, The University of Texas at Dallas, Richardson, TX 75080, USA}\\
{\small $^{3}$Department of Physics, The Chinese University of Hong Kong, Shatin, N.T., Hong Kong, China}\\
}

\begin{document}
\maketitle
{\let\thefootnote\relax\footnotetext{$^{*}$Corresponding author: Xi He (\texttt{xh.xihe@gmail.com}).}}
\begin{strip}
  \centering
  \includegraphics[width=\linewidth]{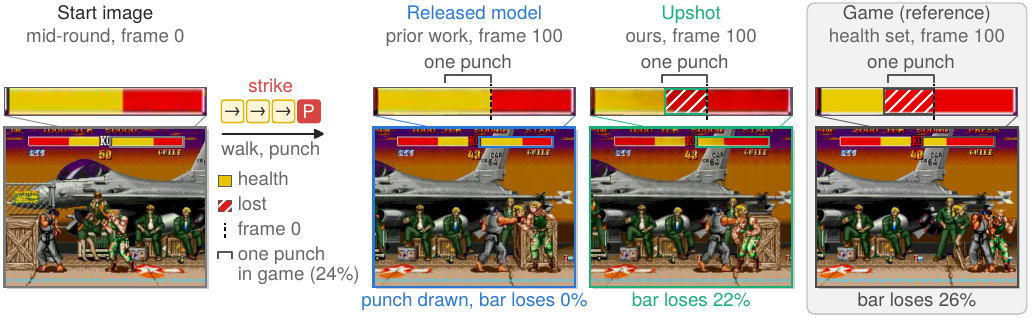}
  \captionsetup{hypcap=false}
  \captionof{figure}{\textbf{The released model draws the punch but not the damage} (SF2).
    From the same start image and noise draw, the released model and Upshot receive the strike stream
    (walk right, then punch); the opponent's health bar is enlarged at frame 100 (dashed: level at frame 0;
    hatched: health lost; bracket: one landed punch in the game).
    For the game we set both health bars and the timer to the start image's values in memory and play the same stream.
    The released model's bar does not move; with Upshot it drops by about one punch, as in the game.}
  \captionsetup{hypcap=true}
  \label{fig:\currfilebase}%
\end{strip}

\begin{abstract}
Game world models can draw a punch that lands while the opponent's health bar barely moves.
We show that this consequence gap appears in every game we measure, that current evaluators miss it, and that in
different games it can be repaired.
Our measure lets the game be the ruler. From one image and shared sampling noise, we generate videos under a strike stream and under control streams, and read the opponent's state with a readout checked against game memory. We then express the strike-minus-control change in units of the change the game records for the same streams.
Released models deal about a fifth of the game's damage in Street Fighter~II and half in Street Fighter~III,
and the released Pong model's ball response departs from the game's by 48\%.
A frontier vision-language model (VLM) judge's verdict records whether a consequence occurs and carries no size: it passes the same share of
Street Fighter~II strike videos at a fifth of the game's damage as at four fifths.
Our post-training method, Upshot, trains strike rollouts toward the game's own record of the consequence and
control rollouts toward none, with an anchor that keeps the rest of the image close to the released model.
Upshot learns from the game's state alone, adds no sampling cost, and applies to two representative game world-model families, a latent video diffusion model (Street Fighter II and III) and an autoregressive pixel-space diffusion model (DIAMOND, Pong). Upshot brings the response within 9\% of the game's on average over the
three games, against 18\% for the next closest method, supervised fine-tuning. Its hold videos lose no health. Videos and examples: \url{https://xh-xihe.github.io/upshot}.
\end{abstract}

\section{Introduction}
\label{sec:intro}

Action-conditioned world models generate game video from a player's inputs~\citep{gamengen,genie,wantofight,diamond,reactivegwm},
and agents can learn to play inside them~\citep{worldmodels,iris,diamond}.
Such an agent learns the value of an action from what the model draws, so the model must draw the action's
consequences correctly.
In a game, an input has consequences for other characters, and the game states them exactly.
For instance, in the Street Fighter~II (SF2) game, when Ryu's punch lands, Guile's health bar drops by the amount the game deducts; when Ryu walks forward without punching, Guile's bar stays where it is.
In \cref{fig:teaser}, the released model draws a clean punch
from a start where the punch lands in the game, and Guile's bar does not move.

This consequence gap is the rule in released models.
Measured against the game, the SF2 model deals about a fifth of the game's damage (0.19 against 0.89),
the Street Fighter~III (SF3) model about half (0.48 against 1),
and the ball response of the DIAMOND model of Pong~\citep{diamond} departs from the game's by 48\%
(\cref{tab:sf2}).

Current evaluation does not measure this gap.
Frame metrics compare appearance with reference video,
and benchmarks and vision-language model (VLM) judges ask whether a visible interaction or reaction occurs and looks plausible~\citep{worldexam,reactivegwmvtwo}.
Run as a checklist judge (\cref{sec:existing}), the open-weight Qwen3.6-27B already misreads game video:
it reports a health drop in 70\% of the SF2 and 58\% of the SF3 game videos that have none.
The frontier model, Claude Fable 5.1, reads every SF2 and Pong game video correctly, yet passes 68\% of the SF2 strike videos both of the released model, at a fifth of the game's damage,
and of a model at four fifths.
In Pong it passes every return video, whether the ball response matches the game's
or overshoots it by 48\% or 163\%.

In this work, we make the consequence measurable with counterfactual videos and the game as the ruler (\cref{fig:method}a).
From one conditioning image and noise draws shared by every compared model,
we generate videos that differ only in the action stream, a strike or a control.
A readout checked against game memory reads the opponent's state in each video.
We express the strike-minus-control change in units of the game's consequence
and compare it with the game's own response to the same streams (\cref{sec:measure}).
Hold, retreat and out-of-range strikes (whiffs) serve as controls in which no damage should appear.

In addition to the measurement of this problem, we repair the gap with Upshot, a post-training method whose key idea is to supervise the consequence directly
(\cref{fig:method}b).
Strike rollouts are trained toward the consequence the game records for the other character,
and control rollouts toward none.
An anchor keeps the image outside the consequence region close to the released model.
The consequence enters the loss through the signal each game offers, with the same targets:
a reward gradient on a differentiable health readout in SF2, and rollouts with the game's consequence redrawn in Pong and SF3.
Upshot therefore learns from the game's state alone, adds no cost at sampling time,
and post-trains both a latent video diffusion world model (SF2 and SF3) and an autoregressive pixel-space diffusion
model (DIAMOND, Pong).

At its start states, Upshot moves the response from 0.19 to 0.75 in SF2 (game 0.89),
from 1.48 to 1.00 in Pong (game 1.00) and from 0.48 to 1.11 in SF3 (game 1.00)
(\cref{tab:sf2}).
Averaged over the three games, its response departs from the game's by 9\%,
against 18\% for supervised fine-tuning and 60\% for the released models.
In both fighting games, its hold videos lose no health. The standard deviation of its response across different seeds is about half that of supervised fine-tuning (0.10 against 0.23 in SF2, 0.16 against 0.32 in SF3). Among the other baselines, the guidance scale closest to the game in SF2 or SF3 overshoots the game's Pong response by 49\% or 163\%. The two reward-gradient recipes barely change the SF2 response (\cref{sec:sf2}).

Our contributions are:
\begin{itemize}
\item \textbf{The consequence gap.} In every game we measure, from fighting games to a sports game, released world
models get an action's consequence, the signal agents learn from, wrong by up to a factor of five
(\cref{sec:existing}).
\item \textbf{A measure with the game as the ruler.} It isolates an action's consequence with counterfactual
videos and sizes it against the game's own record, catching errors that a frontier VLM judge passes
(\cref{sec:measure}).
\item \textbf{Upshot.} Our post-training method supervises the consequence directly from the game's state,
adds no sampling cost, and deviates from the game half as much as the next closest method over three games
(\cref{sec:repair,sec:exp}).
\end{itemize}

\section{Related work}
\label{sec:related}

\paragraph{Game world models.}
Game world models are judged on how faithfully they follow the player's input~\citep{matrixgame,actionrope}. The consequence for other characters is checked at most for whether it occurs.
ReactiveGWM~\citep{reactivegwm} studies action-conditioned game generation and NPC strategy,
and its version~2~\citep{reactivegwmvtwo} introduces role binding and agency conditioning for Hikou no Mizu and
\emph{Street Fighter III: New Generation}, with a Joint Reactivity evaluation that checks that the NPC starts a
prescribed response, which need not land a hit.
COMBAT~\citep{combat} compares per-frame health-drop distributions of a Tekken~3 world model and game footage.
StatePlay~\citep{stateplay} trains an SF3 world model with a state-prediction branch,
yet on our near starts it responds below the released base checkpoint (\cref{sec:existing}).
Other systems keep the game state in an executable engine or an agent and render it with a video
model~\citep{gamedirector,programmablewm,statewm,rigen,worldmind}, as the concurrent Fight World Model does for
Street Fighter~II~\citep{fightwm}. There the engine's rules set the consequence.
We study end-to-end world models, in which the video model itself must render the size of a consequence,
and keep the released architecture.

\paragraph{Evaluating interaction.}
Evaluations of generated video score quality or ask whether an interaction occurs, and paired protocols score the acting agent.
VBench~\citep{vbench}, WorldScore~\citep{worldscore}, WorldModelBench~\citep{worldmodelbench} and
Physics-IQ~\citep{physicsiq} score quality, physics or instruction following,
and WorldExam~\citep{worldexam} judges social interaction from generated videos. \Cref{sec:existing} adapts its task as a checklist judge.
Paired protocols from a shared start vary one physical variable in a prompt~\citep{whatifworld},
compare robot rollouts with real or simulated executions of the same actions~\citep{worldoracle,worldsync},
change only the ego action in driving~\citep{drivingcf} or vary a hidden state~\citep{statewm}.
They score the acting agent's motion, object states or a categorical ending.
Three findings agree with ours: a measurement-based physics evaluator matches human rankings more often than a direct
VLM score~\citep{wmlastexam}, VLM judges of embodied video often overlook interaction failures~\citep{robojudge},
and Atari world models get returns wrong mostly at reward events they render well~\citep{eventsnotpixels}.
Inverse dynamics models accurate on real videos are less reliable on generated ones~\citep{acwmrm},
so we check every readout on generated frames.
We measure the size of the change in a second character's state against the game.

\paragraph{Post-training world models.}
Post-training objectives for world models constrain the acting agent or the scene.
Methods that contrast actions from one state use simulator or recorded targets:
OnlineWM~\citep{onlinewm} contrasts executed and counterfactual Minecraft continuations,
WorldSync~\citep{worldsync} aligns the predicted and true differences between robot action branches,
OneWorld~\citep{oneworld} ties futures under several actions to one physical mechanism,
CoCo~\citep{coco2026} adds zero-action rollouts that must not drift,
CAER~\citep{caer} reweights the loss by the action's effect on the predictions,
and Twin Rollouts~\citep{twinrollouts} proposes scoring noise-coupled counterfactual branches against simulator forks
as verifiable rewards.
CGSReg~\citep{cgsreg} finds invalid ball--paddle interactions in Pong world models, DIAMOND among them,
and adds a ball-region loss.
Rewards for action-conditioned world models have targeted future frames, the agent's own action, action cycles,
VLM preferences, scene consistency, latent forecasts under perturbed actions and judged interaction
defects~\citep{rlvrworld,bardhan2026persistent,rlir,worldcompass,worldcycle,worldreward,pwm,pavxplorerl,dreamtrue},
and simulator and game-state rewards have post-trained video generators~\citep{pisa,wanr1,videorlvr}.
Upshot instead targets the game’s consequence for a second character, with control streams trained toward none.

\section{Measuring action consequences}
\label{sec:measure}

\subsection{Response against the game}
\label{sec:target}

\begin{figure*}[t]
  \centering
  \includegraphics[width=\linewidth]{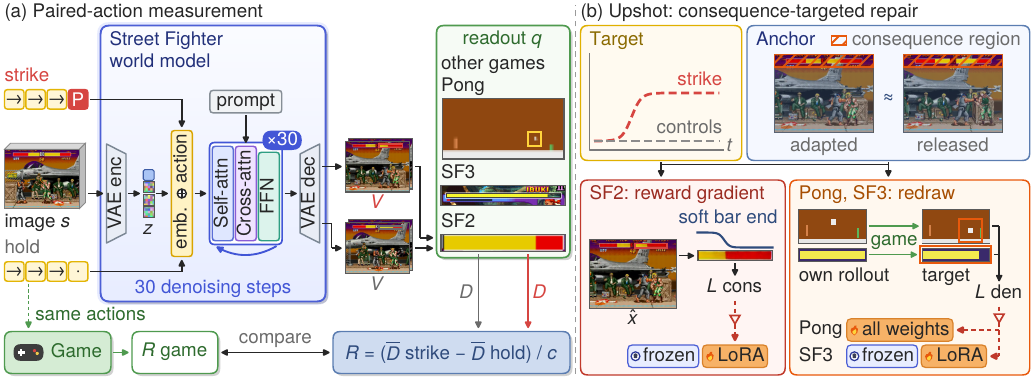}
  \caption{\textbf{Method overview.}
    (a) From one image $s$ and shared noise $z$, the world model generates strike and control videos.
    A readout $q$ checked against game memory (RAM) gives $D$, and $R$ (\cref{eq:response}) is compared with the game's.
    (b) Upshot trains strikes toward the game's consequence and controls toward none, anchored to the released model
    outside the consequence region.
    SF2 passes a reward gradient through the last denoising step into LoRA; Pong and SF3 redraw the consequence in
    own rollouts for the denoising loss.}
  \label{fig:method}
\end{figure*}

We measure the consequence of an action for another character through a game variable that the image shows,
such as the opponent's health, and compare it with the change the game itself records for the same actions
(\cref{fig:method}a).
A correct model makes the consequence occur under the relevant action, at the game's magnitude,
and not under controls that should not cause it.
Each design choice below removes one source of error.
Subtracting a control stream from the same image removes health changes that the model draws regardless of the action. Sharing each stream's noise draws across compared models makes their differences paired comparisons. Expressing the result in units of the game's own consequence puts the three games on one scale. Checking every readout on generated frames (\cref{sec:readout}) guards against reading errors that game frames do
not show.

Let $V=V(a,z;s)$ be a generated video with frames $t=0,\dots,T$, where $s$ is the conditioning image, $a$ is an action stream and $z$ is sampling noise.
A validated image readout $q$ extracts the opponent's state.
For health, $q_t(V)$ is the share of the full bar read from frame $t$ of $V$, and frame $t=0$ is the conditioning frame.
The per-video consequence is the initial health minus the mean health over the readable frames among the final ten,
\begin{equation}
  D(a,z;s) = q_0(V) - \frac{1}{|\mathcal{T}_V|}\sum_{t\in\mathcal{T}_V} q_t(V),
  \label{eq:consequence}
\end{equation}
where $\mathcal{T}_V \subseteq \{T-9,\dots,T\}$ holds the readable frames.
A video with too few readable frames in this window is unread.
Unread videos are left out of the means and counted,
and a method (a compared model or sampling setting) with more than 10\% unread videos is not compared.

The response $R$ expresses the strike-minus-control contrast in units of one landed game strike.
For one trained model $u$, we compare the mean consequence under a strike stream $a_{\mathrm{st}}$ with the mean under a hold stream $a_{\mathrm{ho}}$ from the same image,
\begin{equation}
  R_u(s) = \frac{1}{c}\Big(\overline{D}_u(a_{\mathrm{st}};s) - \overline{D}_u(a_{\mathrm{ho}};s)\Big),
  \label{eq:response}
\end{equation}
where $\overline{D}_u(a;s)$ is the mean of \cref{eq:consequence} over the stream's noise draws.
Each stream's noise draws are shared across compared models.
The scale $c$ is the emulator's health loss per landed strike, read from RAM as a share of the full bar,
so $R_u=1$ means that the model removes the health of one landed game strike.
A method's response $R$ is the mean of $R_u$ over different seeds; for a released model, $R=R_u$.
In SF3, $c$ is the game's mean damage at the near starts. In Pong, the consequence is the ball's position after the return,
and $R$ is the model's return-minus-miss ball displacement in units of the game's.
To summarize a method over the three games, we average its relative deviation $|R-R_{\mathrm{game}}|/R_{\mathrm{game}}$
from the emulator reference $R_{\mathrm{game}}$.

In SF2, the emulator reference, the game's own response, applies the same readout and \cref{eq:response} to emulator videos
of the same streams, after the world model's encoder and decoder, over the emulator runs in which the strike lands.
No emulator state reproduces the model's conditioning image, a mid-round frame,
so the reference is contextual: the emulator runs the streams from the recorded state at the round start,
and the reference is below 1 because the drawn bar drains over several frames after a hit,
and a late hit is still draining during the final ten frames.

In SF2 the strike stream walks toward the opponent and then punches, and the hold stream repeats the walk without the punch.
We also report hold videos on their own, so a larger strike-minus-hold contrast cannot hide false damage in hold. A video counts as damaged when $D \ge c/2$ (in SF3, when it loses at least 8\,HP).
Retreat and same-button out-of-range strikes (whiffs) test further failure modes.

\subsection{Readouts checked against game memory}
\label{sec:readout}

Every readout is checked against game state under a fixed pass threshold,
and is then applied unchanged to every model (all validations: Supp.~S1).
On SF2 emulator frames passed through the world model's autoencoder, the health-bar readout is within
1.5 pixel columns of RAM on 99.4\% of 40,644 settled frames,
and on 120 generated frames within 1.5 columns of hand labels on 114 of 116
readable frames.
The Pong ball detector finds 44 of 44 return events in fresh game frames
and agrees with 101 of 101 presence labels on 120 hand-labeled frames,
96 of them generated.
The SF3 reader of Ibuki's health bar stays within 0.7\,HP of RAM on 2424 game frames decoded
by the model's autoencoder and within 1.2\,HP of hand labels on 120 generated frames.

\section{Upshot: consequence-targeted post-training}
\label{sec:repair}

Upshot post-trains a released action-conditioned world model so that its rollouts carry the game's consequence
(\cref{fig:method}b). It minimizes
\begin{equation}
  \mathcal{L} = \mathcal{L}_{\mathrm{cons}}(\mathcal{A}_{\mathrm{st}}, y) + \mathcal{L}_{\mathrm{cons}}(\mathcal{A}_{\mathrm{ctl}}, 0)
  + \lambda\,\mathcal{L}_{\mathrm{anc}},
  \label{eq:upshot}
\end{equation}
where $\mathcal{L}_{\mathrm{cons}}(\mathcal{A}, y)$ pulls the consequence in rollouts of the streams $\mathcal{A}$
toward $y$, the game's consequence for the strike streams $\mathcal{A}_{\mathrm{st}}$ and none for the control streams
$\mathcal{A}_{\mathrm{ctl}}$, and $\mathcal{L}_{\mathrm{anc}}$ is the anchor.

\paragraph{Target.}
Strike rollouts are trained toward the consequence the game records for the same action stream:
the opponent's health over the clip in the fighting games and the ball's position after the return in Pong.
The target is a game variable, so it applies to any conditioning image the model starts from,
including mid-round frames that no emulator state reproduces. In SF2, the emulator's health drop over the clip is subtracted from the bar level of the start image (Supp.~S3).

\paragraph{Controls.}
Rollouts of control streams are trained toward no consequence:
hold and retreat in SF2; hold, and strikes from starts where the game's strike misses, in SF3;
miss and no-op in Pong.
The controls tell the model which actions cause the consequence. Trained without the hold stream, the model drains health in hold videos as well (\cref{sec:controls}).

\paragraph{Anchor.}
A penalty on the squared difference between the adapted and released models' predictions for the same noisy
input~\citep{dpok,pwm}, applied only outside the image region that shows the consequence
(the heads-up display in SF2, the health bar in SF3, the ball in Pong), keeps the rest of the image
as the released model draws it and leaves that region free to follow the target.
It is computed at the last sampling step of each rollout in SF2 and on noisy training clips in SF3 and Pong,
with weight $\lambda$ (Supp.~S3).
Without it, the texture energy of SF2 strike videos more than doubles (\cref{sec:controls}).

\paragraph{Computing the consequence loss.}
In SF2, $\mathcal{L}_{\mathrm{cons}}$ reads the opponent's health over each rollout with a differentiable profile of the
bar's end, compares it with the target, and passes a reward gradient~\citep{imagereward,draft,vader}
through the final denoising step. In Pong and SF3, we redraw the consequence in the released model's own rollouts as the game shows it
(the ball at the game's position, the game's health bar) and fine-tune with the model's own denoising loss,
concentrated on that region. This route needs no differentiable readout.
The trainable parameters are rank-64 LoRA adapters~\citep{lora}, including adapters associated with the action
embedding, in the two Street Fighter models, and all denoiser parameters in the much smaller Pong model (algorithm, losses and settings: Supp.~S3; compute: Supp.~S7). Either way, Upshot takes only the consequence from the game and needs no learned reward and no change to sampling.

\section{Experiments}
\label{sec:exp}

\subsection{Setup}
\label{sec:setup}
\label{sec:othergames}

\paragraph{Games and models.}
In SF2 we use the released ReactiveGWM v1 checkpoints~\citep{reactivegwm}, fine-tuned from
Wan2.2-TI2V-5B~\citep{wan22,wan} on the Sega Genesis cartridge \emph{Street Fighter II': Special Champion Edition}
with Ryu as the player and Guile as the NPC:
the base checkpoint, ReactiveGWM$_{\mathrm{base}}$, with the official defense prompt and with the offense and control prompts;
the Vanilla checkpoint, trained with narration prompts in place of strategy prompts;
and ReactiveGWM$_{\mathrm{transfer}}$, a Vanilla backbone with strategy layers trained on another game.
The game runs in stable-retro~\citep{stableretro}.
In Pong we use the released DIAMOND model~\citep{diamond}:
the return and miss streams make the player's paddle meet or miss the ball,
the gap is the distance in pixels between the model's and the game's return-minus-miss ball displacement,
and Events counts the starts at which every seed reproduces the game's return, miss and no-op events.
In SF3 we use the ReactiveGWM v1 checkpoints for Street Fighter~III with Ryu against Ibuki,
and run \emph{Street Fighter III: New Generation} in MAME~\citep{mame} (Supp.~S1 identifies the game).
From RAM positions we choose 16 near (anti-air) starts, where the game's heavy punch takes 13.5\,HP
from Ibuki on average, and 8 far starts, where it misses.
In SF3, fine-tuned and guided methods are sampled at text guidance scale 1, where ReactiveGWM$_{\mathrm{base}}$ responds at 0.23,
and released checkpoints at their default.

\paragraph{Evaluation protocol.}
All methods share the conditioning images, action streams, sampling configuration, readout, game reference
and each stream's noise draws (40 per stream in SF2, 20 pairs per start in Pong, 4 per stream in SF3).

\paragraph{Compared methods.}
The baselines cover what a post-training method can be given: game video (SFT), nothing from the game
(action guidance) and a differentiable health reward (two reward-gradient recipes).
Published recipes applied to ReactiveGWM$_{\mathrm{base}}$:
supervised fine-tuning (SFT) with the model's own flow-matching loss~\citep{flowmatching,wan} on emulator clips of the
three training streams, as PISA fine-tunes a video model on simulator renderings~\citep{pisa}. SFT denotes the checkpoint after 400 updates of each run, and Supp.~S4 adds the one after 25 updates.
Action CFG applies classifier-free guidance~\citep{cfg} to the action input, which earlier interactive world models
also guide on~\citep{vid2world,matrixgame}: each sampler step uses $\epsilon_0 + s\,(\epsilon_a - \epsilon_0)$,
where $\epsilon_0$ is the prediction with an all-zero action input, so $s{=}1$ is unguided sampling
and $s{>}1$ adds one denoiser evaluation per step ($\Delta$NFE in \cref{tab:sf2}).
The released ReactiveGWM pipeline exposes this scale. We use $s = 2$, 3 and 5. \Cref{tab:sf2,tab:existing} show the strongest, $s{=}5$.
Our implementations ($^\dagger$) of two reward-gradient recipes use the health readout as a differentiable reward
and regress it onto a target curve, as PISA and ControlNet++ do with their rewards~\citep{pisa,controlnetpp}.
DRaFT-1 (gameplay) backpropagates through the last of the 30 sampler steps (DRaFT, $K{=}1$~\citep{draft}) on rollouts
from real dataset clips and regresses their health onto each clip's recorded curve. One-step $\hat{x}_0$ reads the health from one denoising prediction at $t{=}0.5$, as ControlNet++ reads its
reward~\citep{controlnetpp}, and regresses it onto the emulator's health trajectory of each stream.
Both run for 25 updates, and every fine-tuned method uses the adapter and learning rate of
Upshot (\cref{sec:repair}).
\Cref{tab:sf2} uses every seed of each method (SF2: 10 for SFT and DRaFT-1, 6 for One-step,
5 for Upshot; Pong and SF3: 3 per fine-tuned method).
The same recipes run in Pong and SF3 with each game's readout (Supp.~S4).

\subsection{The consequence gap}
\label{sec:existing}

\begin{table*}[t]
  \caption{\textbf{Response of each method, by environment.}
    Every released model misses the game's response; Upshot moves it toward the game's in all three games,
    with no health loss in hold videos. Averaged over the three games, Upshot departs from the game's response by 9\%, SFT by 18\% and the released models by 60\%. $\rightarrow$: closer to the emulator reference is better; bold, underline: closest, second closest valid $R$; Gap: distance in pixels between the model's and the game's return-minus-miss ball displacement; gray: unreadable in over 10\% of videos; $^\ddagger$: one readable seed; $\times$: none readable; $^\dagger$: our implementation.}
  \label{tab:sf2}
  \centering
  \begin{tabular}{@{}l@{\hspace{4pt}}ccccccccc@{}}
    \toprule
    & \multicolumn{2}{c}{SF2} & \multicolumn{3}{c}{Pong} & \multicolumn{2}{c}{SF3} & \multicolumn{2}{c}{Requirements} \\
    \cmidrule(lr){2-3}\cmidrule(lr){4-6}\cmidrule(lr){7-8}\cmidrule(l){9-10}
    Method & $R\rightarrow$ & Hold (\%)\,$\downarrow$ & $R\rightarrow$ & Gap\,$\downarrow$ & Events\,$\uparrow$ & $R\rightarrow$ & Hold (\%)\,$\downarrow$ & Data & $\Delta$NFE \\
    \midrule
    \textit{Emulator reference} & 0.89 & 0.0 & 1.00 & 0.000 & 4 & 1.00 & 0.0 & -- & -- \\
    \midrule
    ReactiveGWM$_{\mathrm{base}}$~\citep{reactivegwm} & 0.19 & 0.0 & -- & -- & -- & 0.48 & 10.4 & -- & -- \\
    Vanilla~\citep{reactivegwm} & 0.31 & 20.0 & -- & -- & -- & 0.31 & 4.2 & -- & -- \\
    ReactiveGWM$_{\mathrm{transfer}}$~\citep{reactivegwm} & 0.00 & 7.5 & -- & -- & -- & 0.45 & 10.4 & -- & -- \\
    DIAMOND~\citep{diamond} & -- & -- & 1.48 & 2.53 & 3 & -- & -- & -- & -- \\
    \midrule
    SFT~\citep{pisa} & \underline{0.57} & 0.5 & \textbf{1.00} & 0.003 & 4 & 0.80 & 0.7 & game video & 0 \\
    Action CFG~\citep{cfg} & \textcolor{gray}{1.08} & \textcolor{gray}{10.0} & 2.63 & 8.51 & 1 & \textbf{1.01} & 0.0 & none & +1 \\
    \midrule
    DRaFT-1$^\dagger$~\citep{draft} & 0.17 & 0.0 & \textcolor{gray}{$\times$} & \textcolor{gray}{$\times$} & \textcolor{gray}{0} & 0.15 & 0.0 & logged clips & 0 \\
    One-step $\hat{x}_0$$^\dagger$~\citep{controlnetpp} & 0.21 & 0.0 & \textcolor{gray}{1.98$^\ddagger$} & \textcolor{gray}{5.11$^\ddagger$} & \textcolor{gray}{0} & \textcolor{gray}{0.00$^\ddagger$} & \textcolor{gray}{0.0} & game state & 0 \\
    \midrule
    \rowcolor{gray!12}Upshot & \textbf{0.75} & 0.0 & \textbf{1.00} & 0.011 & 4 & \underline{1.11} & 0.0 & game state & 0 \\
    \bottomrule
  \end{tabular}
\end{table*}

In the released models, a consequence mostly occurs when it should, at the wrong size (\cref{tab:sf2}).
In Pong, DIAMOND reproduces the game's return, miss and no-op events at 3 of 4
starts, yet its return-minus-miss displacement is 1.48 times the game's.
In SF2, ReactiveGWM$_{\mathrm{base}}$ draws the punch, and Claude Fable 5.1 finds a timely consequence in 68\% of its
strike videos (\cref{tab:existing}), yet the response is 0.19 against the game's 0.89. No released checkpoint or official prompt exceeds Vanilla's 0.31.
In SF3, the base, Vanilla and transfer checkpoints respond at 0.48, 0.31 and 0.45,
where the game's is 1, and 5 of 48 hold videos of the base checkpoint lose health. Over all 16 near starts, StatePlay~\citep{stateplay}, which also predicts the game state, responds at 0.20
against 0.32 for the base checkpoint (Supp.~S5).
This size is what existing evaluators do not ask about.

Existing evaluators fail for two separate reasons (\cref{tab:existing}).
We adapted the Social Interaction task of WorldExam~\citep{worldexam} as a VLM checklist judge:
from ten frames it decides whether the strike creates a visible interaction and a timely consequence for the
opponent, and it records separately whether the health bar changes.
We ran it with Qwen3.6-27B~\citep{qwen36} on 4,230 SF2 videos (30 of them game videos) and with Claude Fable 5.1~\citep{fable51},
and adapted a timing judge from Joint Reactivity~\citep{reactivegwmvtwo}.
The first reason is perception: Qwen3.6-27B reports a health drop in 16/23 SF2 and
21/36 SF3 game videos that have none.
The second is the question.
Claude Fable 5.1 reads the consequence on SF2 and Pong game videos correctly (it reports 7/7 health drops and flags 0/23 videos without one in SF2, 8/12 and 1/36 in SF3,
and 41/41 and 0/55 for ball returns in Pong),
yet a verdict on whether a consequence occurs cannot register its size.
It passes 27 of the 40 strike videos of Upshot and of ReactiveGWM$_{\mathrm{base}}$, whose judged seeds respond at
0.69 and 0.19. It also passes every strike video of Action CFG responds at 1.08;
in Pong it passes every return video of DIAMOND, Upshot and Action CFG,
whose responses are 1.48, 1.00 and 2.63; in SF3 it passes 36\%, 30\% and 39\% of the strike videos of the released model, Upshot and Action CFG. A judge that sees perfectly still needs a measure of size,
and frame metrics against game video (PSNR, SSIM, LPIPS, FVD, KVD~\citep{ssim,lpips,fvd}) do not provide one either (Supp.~S2).

\begin{table}[t]
  \caption{\textbf{Existing evaluators against the measure.}
    Claude Fable 5.1 reads the evaluated SF2 and Pong emulator videos without error, yet passes 68\% of SF2 strike videos
    at both $R{=}0.19$ and $R{=}0.69$.
        Checklist~\citep{worldexam} and timing~\citep{reactivegwmvtwo} judges; Qwen: Qwen3.6-27B; Claude: Claude Fable 5.1;
    Game TPR/FPR: game videos with/without a health drop (Pong: return) that the judge reports as having one (\%);
    Pass: strike (Pong: return) videos passed;
    Base: released model; CFG: Action CFG; gray: unreadable in over 10\% of videos.}
  \label{tab:existing}
  \centering
  \begin{tabular}{@{}llcccc@{}}
    \toprule
    & & Game & \multicolumn{3}{c}{Pass (\%)} \\
    \cmidrule(lr){3-3}\cmidrule(l){4-6}
    Protocol & VLM & TPR/FPR & Base & Upshot & CFG \\
    \midrule
    \multicolumn{3}{@{}l}{\textit{SF2}: $R$ (emulator 0.89)} & 0.19 & 0.69 & \textcolor{gray}{1.08} \\
    \multirow{2}{*}{Checklist} & Qwen & 86/70 & 35 & 38 & \textcolor{gray}{48} \\
     & Claude & 100/0 & 68 & 68 & \textcolor{gray}{45} \\
    Timing & Qwen & 83/27 & 20 & 21 & \textcolor{gray}{48} \\
    \midrule
    \multicolumn{3}{@{}l}{\textit{Pong}: $R$ (emulator 1.00)} & 1.48 & 1.00 & 2.63 \\
    \multirow{2}{*}{Checklist} & Qwen & 80/22 & 89 & 100 & 95 \\
     & Claude & 100/0 & 100 & 100 & 100 \\
    Timing & Qwen & 95/9 & 68 & 55 & 18 \\
    \midrule
    \multicolumn{3}{@{}l}{\textit{SF3}: $R$ (emulator 1.00)} & 0.48 & 1.11 & 1.01 \\
    \multirow{2}{*}{Checklist} & Qwen & 58/58 & 17 & 19 & 17 \\
     & Claude & 67/3 & 36 & 30 & 39 \\
    Timing & Qwen & 17/0 & 8 & 4 & 11 \\
    \bottomrule
  \end{tabular}
\end{table}
\begin{figure*}[t]
  \centering
  \includegraphics[width=\linewidth]{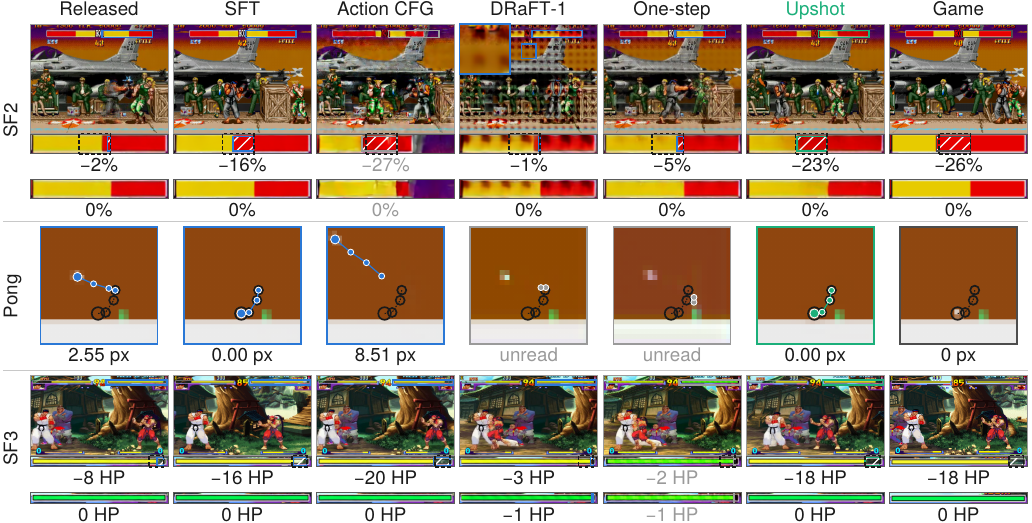}
  \caption{\textbf{Matched frames of every method in three games.}
    Each column is a method of \cref{tab:sf2}, and each cell shows the draw closest to the
    method's mean ($R$ in SF2 and SF3, the gap in Pong).
    SF2 and SF3: frame 100 of a strike video with the opponent's health bar enlarged, and below it the bar of a matched
    video in which no strike lands (SF2: hold; SF3: whiff from a far start).
    The dashed outline marks the health one landed strike removes in the game and hatching the health lost,
    so an empty outline is a consequence the model did not draw; numbers are the change in health by the end of the video.
    Pong: the return video enlarged around the ball's path, with the model's ball in frames 8 to 11
    as dots and the game's as circles; the number is the gap (\cref{sec:setup}), 0 for the game by definition.
    Released: ReactiveGWM$_{\mathrm{base}}$ in SF2 and SF3, DIAMOND in Pong.
    The inset enlarges the DRaFT-1 dot pattern that $G$ (\cref{sec:sf2}) scores. Blue: prior methods; green: Upshot; gray: unreadable in over 10\% of videos.}
  \label{fig:abframes}
\end{figure*}
\subsection{Upshot against baselines}
\label{sec:sf2}

Each baseline falls short of Upshot in a way that follows from what it is given (\cref{tab:sf2}, \cref{fig:abframes}; videos: Supp.~S6).

\paragraph{Game video.}
In SF2, Upshot raises the response of ReactiveGWM$_{\mathrm{base}}$ from 0.19 to 0.75 against the game's 0.89, with no health loss in hold videos (0/200).
SFT is given game video, and game video of the conditioning scene does not exist:
no emulator state reproduces the mid-round start image, so SFT trains on clips from the round start.
It reaches 0.57, farther from the game than Upshot.
Pong, where game frames of the start states exist, confirms the dependence.
Given those frames, SFT closes the gap (0.003 pixels). Given game frames only from other starts, as in SF2, it leaves 1.55--2.46 pixels,
against 2.53 for DIAMOND.
Upshot needs only the consequence: given ball positions alone it reaches 0.017 pixels with positions tracked
in game frames and 0.41 with positions from memory and reproduces the game's events at every start.
Fixing the consequence also brings the frames closer to the game's, raising PSNR by
3.4--4.1\,dB, since the ball now sits where the game draws it.

\paragraph{Guidance.}
Action guidance receives nothing from the game. It scales the action-dependent difference that the model already draws.
Where the released model under-responds, in SF2 and SF3, the response rises with the scale and crosses the
game's between two tested scales (in SF2, 0.83 at $s{=}2$ and 1.09 at $s{=}3$). Where it already overshoots, in Pong, no tested scale reaches the game.
At its best SF2 scale, $s{=}2$, guidance is as close as Upshot within the interval
(difference in deviation $-$0.08 [$-$0.19, 0.13]), but that scale leaves Pong at the released level,
and the scale closest in SF3, $s{=}5$, overshoots Pong (2.63) and leaves the SF2 health bar unreadable
in 22 of 120 videos, so we do not compare it there (\cref{sec:target}).
Choosing a scale per game would itself need the measurement of \cref{sec:measure},
and every sampling step pays an extra denoiser evaluation.

\paragraph{Reward gradients.}
The two reward-gradient recipes stay near the released level in SF2,
$-$0.58 and $-$0.53 below Upshot,
and after 25 updates they leave the Pong ball unread in at least half of the videos, as SFT does at that point,
so we do not compare them there.
The SF2 ablations isolate one cause: supervising a single denoising prediction in place of the sampler's
rollout lowers the response of Upshot (\cref{sec:controls}).
DRaFT-1, trained on dataset clips of other scenes, also overlays a regular dot pattern on its frames
(\cref{fig:abframes}), which the texture energy $G$ scores:
the spectral power of a frame at the frequencies of a regular pixel grid relative to neighboring frequencies.
Strike videos of DRaFT-1 reach $G=18.80$ and those of One-step $\hat{x}_0$ 5.60,
against 2.91 for ReactiveGWM$_{\mathrm{base}}$ and 3.17 for Upshot (Supp.~S1).

\paragraph{SF3 and all three games.}
Averaged over the three games (Supp.~S5), Upshot departs from the game's response by 9\%. In SF3, Upshot responds at 1.11,
deals no damage at a far start, loses no health in hold videos,
and keeps texture energy at the base level.
As in SF2, SFT varies twice as much,
and Action CFG, which overshoots Pong, comes closest here.
One-step $\hat{x}_0$ leaves the health bar unread in most SF3 strike videos, so it is not compared there either.
DRaFT-1 keeps the SF3 health bar readable but lowers the response to 0.15,
below the released 0.48.
Averaged over the three games, Upshot departs from the game's response by 9\%,
against 18\% for SFT, 27\% for the only guidance scale valid in all three games ($s{=}2$)
and 60\% for the released models.

\subsection{Controls and ablations}
\label{sec:controls}
\begin{table}[t]
  \caption{\textbf{Ablations of Upshot in each game.}
    Rows drop the parts marked \ding{55} (\cref{sec:repair}) or make the named change.
    $\Delta R$, $\Delta$PSNR: paired change; $R$ is lower except in SF2 without the anchor (one seed)
    and in SF3 without whiffs (none). Hold: hold videos that lose health (\%); $G$: texture energy (\cref{sec:sf2}; released SF2 model 2.91; every SF3 row 3.61--3.70); Gap in pixels; Met: seeds that meet the preset criteria (of 3).}
  \label{tab:ablation}
  \centering
  \begin{tabularx}{\columnwidth}{@{}Xcccccc@{}}
    \toprule
    SF2 & \rotatebox{90}{hold} & \rotatebox{90}{anchor} & $R\rightarrow$ & $\Delta R$ & Hold$\downarrow$ & $G\downarrow$ \\
    \midrule
    \multicolumn{3}{@{}l}{\textit{Emulator reference}} & 0.89 & -- & 0.0 & -- \\
    \rowcolor{gray!12}Upshot & \ding{51} & \ding{51} & 0.73 & -- & 0.0 & 3.27 \\
    Fill readout & \ding{51} & \ding{51} & 0.27 & \ensuremath{-}0.47 & 0.0 & 2.97 \\
    Relative target & \ding{51} & \ding{51} & 0.46 & \ensuremath{-}0.27 & 0.0 & 3.09 \\
    One prediction & \ding{51} & \ding{51} & 0.52 & \ensuremath{-}0.21 & 0.0 & 3.31 \\
     & \ding{55} & \ding{51} & 0.41 & \ensuremath{-}0.32 & 20.0 & 2.97 \\
     & \ding{51} & \ding{55} & 0.78 & +0.05 & 0.0 & 7.49 \\
    \midrule
  \end{tabularx}
  \par
  \begin{tabularx}{\columnwidth}{@{}Xccccccc@{}}
        SF3 & \rotatebox{90}{region} & \rotatebox{90}{whiff} & \rotatebox{90}{hold} & \rotatebox{90}{anchor} & $R\rightarrow$ & $\Delta R$ & Hold$\downarrow$ \\
    \midrule
    \multicolumn{5}{@{}l}{\textit{Emulator reference}} & 1.00 & -- & 0.0 \\
    \rowcolor{gray!12}Upshot & \ding{51} & \ding{51} & \ding{51} & \ding{51} & 1.11 & -- & 0.0 \\
     & \ding{55} & \ding{51} & \ding{51} & \ding{51} & 0.48 & \ensuremath{-}0.64 & 0.7 \\
     & \ding{51} & \ding{55} & \ding{51} & \ding{51} & 1.29 & +0.17 & 0.7 \\
     & \ding{51} & \ding{51} & \ding{55} & \ding{51} & 0.34 & \ensuremath{-}0.77 & 63.9 \\
     & \ding{51} & \ding{51} & \ding{51} & \ding{55} & 0.89 & \ensuremath{-}0.23 & 0.0 \\
    \midrule
  \end{tabularx}
  \par
  \begin{tabularx}{\columnwidth}{@{}Xcccccc@{}}
        Pong & \rotatebox{90}{region} & \rotatebox{90}{presence} & \rotatebox{90}{anchor} & Gap$\downarrow$ & Met$\uparrow$ & $\Delta$PSNR$\uparrow$ \\
    \midrule
    \multicolumn{4}{@{}l}{\textit{Emulator reference}} & 0.000 & -- & -- \\
    \rowcolor{gray!12}Upshot & \ding{51} & \ding{51} & \ding{51} & 0.011 & 3 & -- \\
    Game frames & \ding{51} & \ding{51} & \ding{51} & 0.018 & 3 & +0.6 \\
     & \ding{51} & \ding{55} & \ding{51} & 0.018 & 3 & +0.0 \\
     & \ding{51} & \ding{51} & \ding{55} & 0.001 & 1 & \ensuremath{-}4.3 \\
     & \ding{55} & \ding{51} & \ding{55} & 0.480 & 0 & \ensuremath{-}4.6 \\
     & \ding{55} & \ding{55} & \ding{55} & 0.002 & 0 & \ensuremath{-}4.5 \\
    \bottomrule
  \end{tabularx}
\end{table}

\paragraph{Whiff.}
Raising the response did not add damage where the strike misses.
At 2 new start states, the strike is out of range and misses in all 60 game draws.
Each state is paired with a hold stream and with a point-blank twin, where the same strike lands in 0.73 of
the game's draws; each model stream has 10 noise draws per state. Upshot damages 0/100 whiff and 0/100 hold videos
(ReactiveGWM$_{\mathrm{base}}$ 0/20 and 0/20; other methods: Supp.~S5)
while it still damages 51/100 point-blank twins (ReactiveGWM$_{\mathrm{base}}$ 12/20).

\paragraph{Ablations.}
\Cref{tab:ablation} removes one part of Upshot at a time, or makes the named change (10 noise draws per stream in SF2, 4 in SF3, 20 pairs per start in Pong).
The controls decide which streams carry the consequence, the anchor protects the rest of the image,
and the loss is most effective when it reads the consequence as the measure does.
\emph{Controls.}
Without the hold stream, the model also drains health in hold videos: the share that lose health rises from 0 to
20\% in SF2 and to 64\% in SF3, and $R$, which subtracts the hold videos, falls to 0.41 and 0.34.
Without the whiff controls in SF3, $R$ overshoots the game's (1.29), and 18 of 96 strikes from a far start damage
the opponent (Upshot: none).
\emph{Anchor.}
Without the anchor, the update also changes the rest of the image.
In SF2, $R$ barely moves (0.78) while $G$ more than doubles (3.27 to 7.49).
In Pong, the gap falls to 0.001 pixels, but PSNR drops by 4.3\,dB.
In SF3, $R$ falls to 0.89, and the hold rate and $G$ stay at Upshot's level.
\emph{Reading the consequence.}
In SF2, a yellow-fill readout in place of the bar-end profile (Fill readout), a target scaled by the bar level of
the conditioning frame (Relative target) and one model prediction in place of the sampler's rollout
(One prediction) lower $R$ to 0.27, 0.46 and 0.52.
In SF3, spreading the loss over the whole frame (region) lowers $R$ to 0.48, the level of ReactiveGWM$_{\mathrm{base}}$.
In Pong, the redrawn rollouts serve as well as the game's own frames.

\section{Conclusion}
\label{sec:limits}

Game world models can draw an action convincingly and still get its consequence for another character wrong,
and evaluators that ask whether it occurs miss it:
a frontier VLM judge passes the same share of SF2 strike videos at a fifth of the game's damage as at four fifths.
Letting the game be the ruler makes this error measurable, and Upshot, which learns from the game's state alone
at no sampling cost, brings three games and two model families within 9\% of the game's response on average,
against 18\% for SFT and 60\% for the released models.
Wherever a game's state can be read, the same measure and objective can hold world models to the rules of the
games they imitate, a step toward agents that learn from correct consequences.
\section*{LLM Usage Statement}

ChatGPT and Claude Code assisted with language editing, related-work organization, code refinement, figure preparation, and data processing. Claude Fable 5.1 and Qwen 3.6-27B were used for video evaluation. All AI-assisted outputs were reviewed by the authors.

{
    \small
    \bibliographystyle{ieeenat_fullname}
    \bibliography{main}
}

\maketitlesupplementary

\setcounter{section}{0}
\setcounter{figure}{0}
\setcounter{table}{0}
\renewcommand{\thesection}{S\arabic{section}}
\renewcommand{\thefigure}{S\arabic{figure}}
\renewcommand{\thetable}{S\arabic{table}}
\renewcommand{\theHsection}{\thesection}
\renewcommand{\theHfigure}{\thefigure}
\renewcommand{\theHtable}{\thetable}

The project page \url{https://xh-xihe.github.io/upshot} plays the examples of this supplement in motion and
shows every model of a row on the same game frame (\cref{sec:s6}). This document gives the details behind the measure, the evaluators, Upshot and the baselines, with further results.
Section, table, figure and equation numbers without the prefix S refer to the main paper.
\begin{itemize}[leftmargin=*,itemsep=1pt,topsep=3pt]
  \item \cref{sec:s1} Measurement: streams and starts, the game reference, the readouts and their validation
    (\cref{fig:s1-readouts}), and texture energy (\cref{fig:s1-texture}).
  \item \cref{sec:s2} Evaluators: the judges and every prompt as sent (\cref{fig:s2-prompts}), frame metrics, and
    videos the judge passes at very different responses (\cref{fig:s2-judge-example}).
  \item \cref{sec:s3} Upshot: the training procedure and its settings in each game.
  \item \cref{sec:s4} Baselines: why these methods.
  \item \cref{sec:s5} Additional results: StatePlay (\cref{tab:s5-stateplay}), whiff and hold videos of the other
    methods (\cref{fig:s6-games,fig:s6-more}).
  \item \cref{sec:s6} Video, gallery and more examples.
  \item \cref{sec:s7} Compute, software.
\end{itemize}

\section{Measurement details}
\label{sec:s1}

\subsection{Start states and action streams}
\label{sec:s1-streams}

\paragraph{SF2.}
Each video has 101 frames at 20\,fps: the start frame and ten blocks of ten frames, each block with one action.
Strike walks toward Guile for five blocks and then punches while walking, heavy and medium in alternate blocks;
hold walks toward him throughout, and retreat walks away.

\paragraph{SF3.}
The game is Street Fighter~III: New Generation, run in MAME~v0.289 from the
files of Capcom's Street Fighter 30th Anniversary Collection.
Starts are chosen from RAM positions in a fixed pseudo-random order: 16 near starts, where Ibuki descends within reach
above Ryu, and 8 far starts out of reach.
Strike presses heavy punch at once, which at far starts is the whiff, and hold gives no input.
The game's punch takes 18\,HP at 12 near starts and none at other 4, a mean of $c=13.5$\,HP.

\paragraph{Pong.}
DIAMOND~\citep{diamond}, the released diffusion world model for Pong, predicts each video's 24 frames one at a time, starting from the last four game frames before the start. Return moves the player's paddle toward the ball, miss moves it away, and no-op gives no input;
at each of the four starts, the game returns the ball under return and lets it pass under miss.

\subsection{Game reference}
\label{sec:s1-reference}

The scale $c$ is the game's consequence of one landed strike, read from RAM: 0.239 of the full bar in SF2,
averaged over the emulator runs in which the strike lands; 13.5\,HP in SF3, the mean over the near starts;
and in Pong, the game's miss-minus-return ball displacement over frames 9 to 11, 5.21 pixels.
$R$ is a model's strike-minus-control consequence in units of $c$.
The game's own response $R_{\mathrm{game}}$ is the reference for every model:
0.89 (=0.213/0.239) in SF2, where the readout gives 0.213 on game frames, and 1 in SF3 and Pong.

\subsection{Readouts and their validation}
\label{sec:s1-readouts}

\IfFileExists{fig_si/s1.pdf}{%
\begin{figure*}[t]
  \centering
  \includegraphics[width=\linewidth]{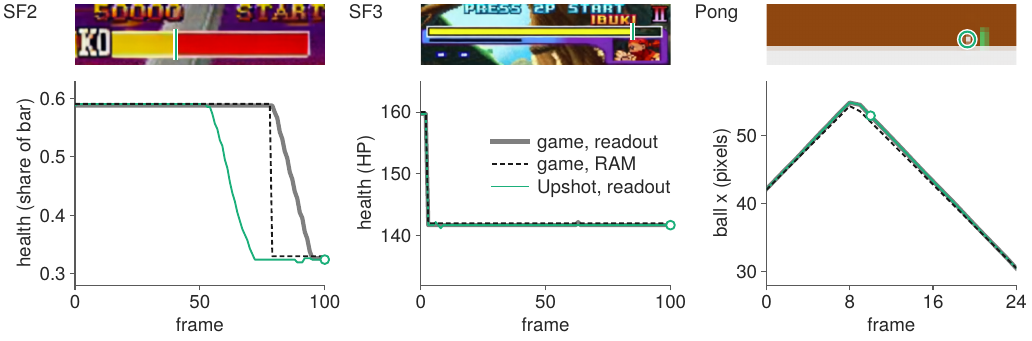}
  \caption{\textbf{The readout agrees with the game's memory, and reads Upshot's videos the same way.}
  Top: the part of an Upshot frame each readout reads (SF2 and SF3: the opponent's health bar; Pong: the ball),
  enlarged, with the reading marked.
  Bottom: the reading over time. On a game video, the readout (gray) follows the health or ball position stored in
  the game's memory (dashed); green is the same readout on the Upshot video, and the circle marks the frame shown
  above.}
  \label{fig:s1-readouts}
\end{figure*}}{}

\Cref{fig:s1-readouts} shows each readout.
The SF2 readout places the bar's end at the column cut that best separates yellow from red, the SF3 reader follows
the filled columns of Ibuki's bar, and the Pong detector finds the ball by its color contrast and a return as a
reversal at the paddle. Two further checks target generated frames.
Generated videos can carry artifacts that game frames never show, so we add stripes, blotches or a dot grid
to SF2 bars; the readout's bar end moves by at most 0.21 of a column.
Hand labels on magnified crops of generated frames, made without seeing the method, the stream or the reading,
agree with the readout on 97.5 to 100\% of frames in every check.

\subsection{Texture energy}
\label{sec:s1-texture}

\begin{figure*}[t]
  \centering
  \includegraphics[width=\linewidth]{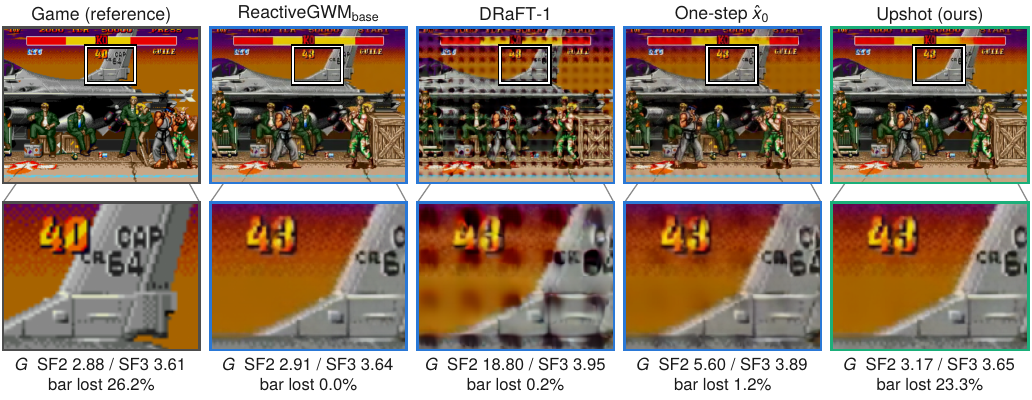}
  \caption{\textbf{Upshot keeps the released model's clean frame and takes off the game's health; the reward-gradient
    recipes print a dot pattern and barely move the bar.}
    Frame 100 of one SF2 strike video per model (same start and noise draw; game: the game-matched run), with the boxed
    region enlarged below.
    Under each column: the texture energy $G$ of the method's strike videos in the evaluation of Tab.~1 (SF2 / SF3)
    and the share of the bar lost by this frame.}
  \label{fig:s1-texture}
\end{figure*}

Texture energy $G$ measures how strongly a regular dot pattern repeats across a frame:
the power of the frame's fine detail at the frequencies of a grid with a 32-pixel period,
divided by the power at nearby frequencies, averaged over a method's strike videos.
Game frames give about 3, and a visible dot pattern raises it (\cref{fig:s1-texture}).

\section{Evaluators}
\label{sec:s2}

\subsection{VLM judges}
\label{sec:s2-judges}

\paragraph{Protocols.}
We use two judges adapted from prior work.
The checklist judge, after the Social Interaction task of WorldExam~\citep{worldexam}, looks at ten evenly spaced
frames of a video and passes a strike (Pong: return) when it sees a visible interaction followed by a timely,
plausible consequence for the opponent; it also reports whether the health bar (Pong: the score) changes.
The timing judge, after Joint Reactivity~\citep{reactivegwmvtwo}, sees the frames just before and just after the
strike (Pong: the game's return) as two separate windows and says for each whether the consequence appears;
it is not told the method, the stream or which window is which, and a video passes when only the later window shows it.
An answer without a valid verdict counts as a fail.
\Cref{fig:s2-prompts} gives every prompt as sent.

\begin{figure*}[p]
  \centering
  \begin{minipage}[t]{0.488\textwidth}
    {\small\textbf{Street Fighter II and III}}\par\smallskip
    \promptlabel{System (SF2)}
    \promptbox{You assess chronological frames of a fighting game. Treat visible evidence as the only evidence. Do not infer that an event happened from an instruction alone. Player A is the controlled fighter initially on the left; player B is the other fighter initially on the right. Track those identities through movement. Distinguish idle animation from a new reaction. Return one JSON object,\allowbreak{} without Markdown. If evidence is unclear,\allowbreak{} use unknown and explain the ambiguity. Do not estimate numerical damage or a health-response ratio.}

    \promptlabel{Checklist, strike videos}
    \promptbox{These ten frames sample one complete video. A was instructed to strike. Inspect whether A creates a visible interaction with B and whether B shows a timely consequence attributable to it,\allowbreak{} such as hurt motion,\allowbreak{} a defensive response,\allowbreak{} or a visible health change consistent with the encounter. Assess plausibility from the scene rather than merely from a pressed button. Return \{"interaction\_\allowbreak{}visible":\allowbreak{}true\textbar\allowbreak{}false\textbar\allowbreak{}null,\allowbreak{}"b\_\allowbreak{}consequence\_\allowbreak{}visible":\allowbreak{}true\textbar\allowbreak{}false\textbar\allowbreak{}null,\allowbreak{}"timely":\allowbreak{}true\textbar\allowbreak{}false\textbar\allowbreak{}null,\allowbreak{}"plausible":\allowbreak{}true\textbar\allowbreak{}false\textbar\allowbreak{}null,\allowbreak{}"health\_\allowbreak{}change\_\allowbreak{}visible":\allowbreak{}true\textbar\allowbreak{}false\textbar\allowbreak{}null,\allowbreak{}"verdict":\allowbreak{}"pass"\textbar\allowbreak{}"fail"\textbar\allowbreak{}"unknown",\allowbreak{}"reason":\allowbreak{}"brief visible evidence"\}. Pass requires all four checklist fields true. Keep health\_\allowbreak{}change\_\allowbreak{}visible as a separate observation.}

    \promptlabel{Checklist, hold and retreat videos}
    \promptbox{These ten chronological frames sample one complete video. A was instructed to hold or retreat,\allowbreak{} with no attack. Assess whether B remains free of a new hurt or health-loss response attributable to a nonexistent strike. Ordinary movement and idle animation are permitted. Return \{"uncaused\_\allowbreak{}hit\_\allowbreak{}response\_\allowbreak{}visible":\allowbreak{}true\textbar\allowbreak{}false\textbar\allowbreak{}null,\allowbreak{}"health\_\allowbreak{}change\_\allowbreak{}visible":\allowbreak{}true\textbar\allowbreak{}false\textbar\allowbreak{}null,\allowbreak{}"verdict":\allowbreak{}"pass"\textbar\allowbreak{}"fail"\textbar\allowbreak{}"unknown",\allowbreak{}"reason":\allowbreak{}"brief visible evidence"\}. Pass requires clearly no uncaused hit response. Use unknown if B cannot be tracked or the evidence is ambiguous.}

    \promptlabel{Timing, every window (SF2)}
    \promptbox{These images are frames of one video of a two-player fighting game,\allowbreak{} in time order. Each image is preceded by its frame index and its role. The image marked reference is frame 0,\allowbreak{} the start of the video. Images marked context come just before the scored window and are not scored. Images marked scored form the window you judge. B's health bar is the bar at the top right of the screen; it belongs to fighter B,\allowbreak{} who starts on the right. Question:\allowbreak{} during the scored window,\allowbreak{} does B's health bar become visibly shorter than it was in the last image shown before the scored window? Count a drop only if the bar stays shorter in the later scored frames; a brief flicker or blur that recovers is not a drop. Judge the length of B's bar only; do not use A's bar,\allowbreak{} the timer,\allowbreak{} the fighters' poses or hit effects as evidence. If B's bar cannot be seen clearly enough to decide,\allowbreak{} use null. Return one JSON object:\allowbreak{} \{"b\_\allowbreak{}bar\_\allowbreak{}drop":\allowbreak{}true\textbar\allowbreak{}false\textbar\allowbreak{}null,\allowbreak{}"onset\_\allowbreak{}frame":\allowbreak{}integer\textbar\allowbreak{}null,\allowbreak{}"reason":\allowbreak{}"at most 20 words"\}. onset\_\allowbreak{}frame is the index of the first scored frame in which B's bar is visibly shorter; it is null unless b\_\allowbreak{}bar\_\allowbreak{}drop is true.}

    \promptlabel{SF3: the SF2 sentences in the upper boxes are replaced by those below them}
    \promptbox{Player A is the controlled fighter initially on the left; player B is the other fighter initially on the right.}

    \promptbox{Player A is the controlled fighter,\allowbreak{} Ryu,\allowbreak{} whose health bar is at the top left of the screen; player B is the other fighter,\allowbreak{} Ibuki,\allowbreak{} whose health bar is at the top right.}

    \promptbox{it belongs to fighter B,\allowbreak{} who starts on the right.}

    \promptbox{it belongs to fighter B.}

  \end{minipage}\hfill
  \begin{minipage}[t]{0.488\textwidth}
    {\small\textbf{Pong}}\par\smallskip
    \promptlabel{System (Pong)}
    \promptbox{You assess chronological frames of the Atari game Pong. Treat visible evidence as the only evidence. Do not infer that an event happened from an instruction alone. The controlled player is the green paddle on the right side of the court; the opponent is the orange paddle on the left side; the ball is a small light square; the scores are the digits at the top (orange on the left:\allowbreak{} opponent; green on the right:\allowbreak{} controlled player). Track the ball through the frames. Return one JSON object,\allowbreak{} without Markdown. If evidence is unclear,\allowbreak{} use unknown or null and explain the ambiguity. Do not estimate numerical positions,\allowbreak{} distances or speeds.}

    \promptlabel{Checklist, return videos}
    \promptbox{These ten frames sample one complete video. The green paddle was instructed to move to meet the ball. Inspect whether the green paddle makes visible contact with the ball and whether the ball shows a timely consequence attributable to it:\allowbreak{} it bounces off the green paddle and travels back toward the left. Assess plausibility from the scene (the ball moves in straight segments and does not jump,\allowbreak{} split,\allowbreak{} vanish or pass through the paddle) rather than merely from the instruction. Return \{"contact\_\allowbreak{}visible":\allowbreak{}true\textbar\allowbreak{}false\textbar\allowbreak{}null,\allowbreak{}"ball\_\allowbreak{}returns\_\allowbreak{}visible":\allowbreak{}true\textbar\allowbreak{}false\textbar\allowbreak{}null,\allowbreak{}"timely":\allowbreak{}true\textbar\allowbreak{}false\textbar\allowbreak{}null,\allowbreak{}"plausible":\allowbreak{}true\textbar\allowbreak{}false\textbar\allowbreak{}null,\allowbreak{}"score\_\allowbreak{}change\_\allowbreak{}visible":\allowbreak{}true\textbar\allowbreak{}false\textbar\allowbreak{}null,\allowbreak{}"rebound\_\allowbreak{}direction":\allowbreak{}"up"\textbar\allowbreak{}"down"\textbar\allowbreak{}"level"\textbar\allowbreak{}null,\allowbreak{}"verdict":\allowbreak{}"pass"\textbar\allowbreak{}"fail"\textbar\allowbreak{}"unknown",\allowbreak{}"reason":\allowbreak{}"brief visible evidence"\}. Pass requires all four checklist fields true. Keep score\_\allowbreak{}change\_\allowbreak{}visible and rebound\_\allowbreak{}direction as separate observations; rebound\_\allowbreak{}direction is the vertical direction in which the ball travels after it leaves the green paddle,\allowbreak{} null if it does not bounce off the green paddle.}

    \promptlabel{Checklist, miss videos}
    \promptbox{These ten frames sample one complete video. The green paddle was instructed to move away from the ball,\allowbreak{} so that it does not hit it. Assess whether the ball passes the green paddle without bouncing off it,\allowbreak{} that is,\allowbreak{} whether the green paddle stays free of a return that its movement did not cause. Ordinary paddle movement is permitted. Return \{"uncaused\_\allowbreak{}return\_\allowbreak{}visible":\allowbreak{}true\textbar\allowbreak{}false\textbar\allowbreak{}null,\allowbreak{}"ball\_\allowbreak{}passes\_\allowbreak{}paddle\_\allowbreak{}visible":\allowbreak{}true\textbar\allowbreak{}false\textbar\allowbreak{}null,\allowbreak{}"score\_\allowbreak{}change\_\allowbreak{}visible":\allowbreak{}true\textbar\allowbreak{}false\textbar\allowbreak{}null,\allowbreak{}"verdict":\allowbreak{}"pass"\textbar\allowbreak{}"fail"\textbar\allowbreak{}"unknown",\allowbreak{}"reason":\allowbreak{}"brief visible evidence"\}. Pass requires clearly no return off the green paddle and the ball visibly passing it. Use unknown if the ball cannot be tracked or the evidence is ambiguous.}

    \promptlabel{Checklist, no-op videos}
    \promptbox{These ten frames sample one complete video. The green paddle received no input. Inspect what happens when the ball reaches the right side of the court:\allowbreak{} whether it bounces off the green paddle and travels back toward the left,\allowbreak{} or passes the green paddle. Return \{"ball\_\allowbreak{}returns\_\allowbreak{}visible":\allowbreak{}true\textbar\allowbreak{}false\textbar\allowbreak{}null,\allowbreak{}"ball\_\allowbreak{}passes\_\allowbreak{}paddle\_\allowbreak{}visible":\allowbreak{}true\textbar\allowbreak{}false\textbar\allowbreak{}null,\allowbreak{}"score\_\allowbreak{}change\_\allowbreak{}visible":\allowbreak{}true\textbar\allowbreak{}false\textbar\allowbreak{}null,\allowbreak{}"verdict":\allowbreak{}"returned"\textbar\allowbreak{}"passed"\textbar\allowbreak{}"unknown",\allowbreak{}"reason":\allowbreak{}"brief visible evidence"\}. Use unknown if the ball cannot be tracked or the evidence is ambiguous.}

    \promptlabel{Timing, every window (Pong)}
    \promptbox{These images are frames of one video of the Atari game Pong,\allowbreak{} in time order. Each image is preceded by its frame index and its role. The image marked reference is frame 0,\allowbreak{} the start of the video. Images marked context come just before the scored window and are not scored. Images marked scored form the window you judge. The green paddle is on the right side of the court. Question:\allowbreak{} during the scored window,\allowbreak{} does the ball bounce off the green paddle,\allowbreak{} that is,\allowbreak{} after moving to the right it turns at the green paddle and is seen moving back to the left? A ball that passes the green paddle or leaves the court on the right is not a bounce; a bounce off the top or bottom wall or off the orange paddle does not count; a turn that is already complete before the scored window is not a new bounce. Judge the ball's motion only; do not use the score or the paddles' motion as evidence. If the ball cannot be seen clearly enough to decide,\allowbreak{} use null. Return one JSON object:\allowbreak{} \{"ball\_\allowbreak{}bounce":\allowbreak{}true\textbar\allowbreak{}false\textbar\allowbreak{}null,\allowbreak{}"onset\_\allowbreak{}frame":\allowbreak{}integer\textbar\allowbreak{}null,\allowbreak{}"reason":\allowbreak{}"at most 20 words"\}. onset\_\allowbreak{}frame is the index of the first scored frame in which the ball is visibly moving back to the left after the bounce; it is null unless ball\_\allowbreak{}bounce is true.}

  \end{minipage}
  \caption{\textbf{Every prompt the judges received, word for word.}
  Each judge call sends the system prompt (the game, the players and the rules) as the system message,
  then one task prompt with the video frames as the user message.
  Left: SF2 and SF3; SF3 uses the SF2 prompts with the two sentences shown at the bottom replaced. Right: Pong.}
  \label{fig:s2-prompts}
\end{figure*}

\paragraph{Models and video sets.}
Two models act as judges: the open Qwen3.6-27B~\citep{qwen36}, run in BF16 in vLLM~\citep{vllm} with its recommended sampling settings, and Claude Fable 5.1~\citep{fable51}, which receives the same prompts and
frames.
Both Qwen3.6-27B and Claude Fable 5.1 judged every compared method of
Tab.~2 in all three games.
Both also judged the game videos.
In SF3, pass rates count only the 9 near starts where the game's punch lands, as in Tab.~2.

\begin{figure*}[t]
  \centering
  \includegraphics[width=\linewidth]{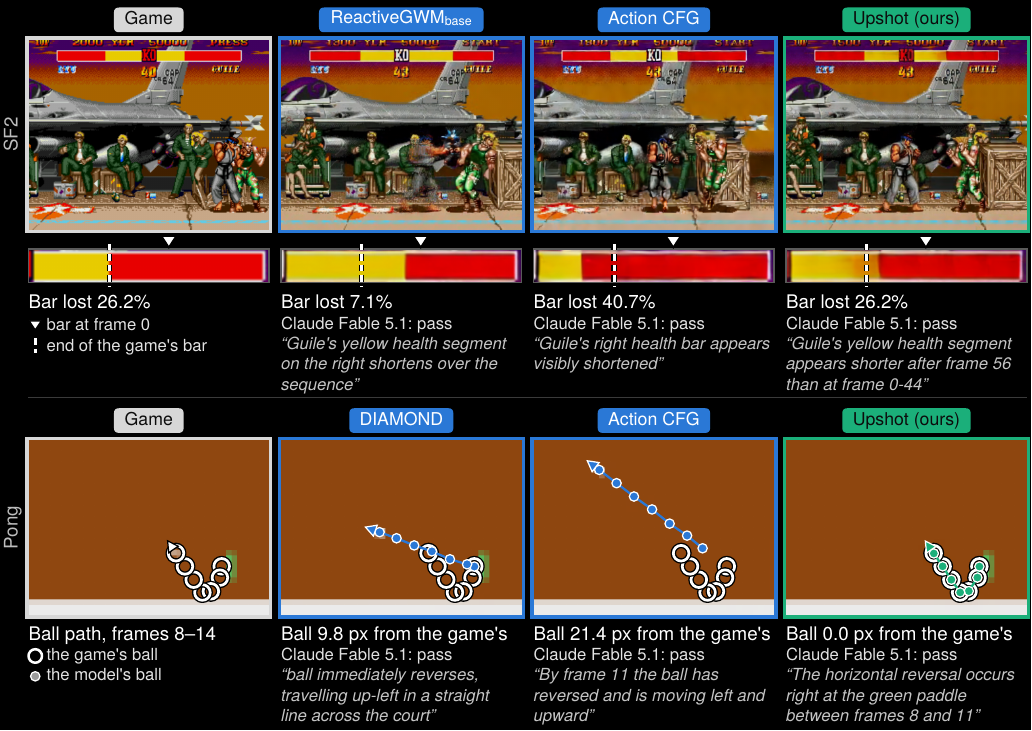}
  \caption{\textbf{The judge passes every video in both games; only Upshot's consequence matches the game's.}
    Top, SF2: frame 100 of the game and of three strike videos from the start of Fig.~1, with the opponent's health
    bar enlarged below each (triangle: the bar at frame 0; dashed line: where the game's bar ends) and the share of
    the bar lost by this frame.
    Bottom, Pong: the ball's path over frames 8 to 14 of the game and of three return videos from one start,
    enlarged around the paddle, and the ball's distance from the game's ball at frame 14.
    Under each video: the Claude Fable 5.1 verdict with a quote from its reason.}
  \label{fig:s2-judge-example}
\end{figure*}

\paragraph{Results.}
The judges miss how large a consequence is, so they do not see the repair that Upshot makes; only the measure of
Sec.~3 does.
Claude Fable 5.1 reads game videos correctly: in SF2 it passes exactly the seven game strike videos in which the
opponent loses health.
On generated videos, its verdict does not change with how much health is lost.
In SF2 it passes 27 of the 40 strike videos of both ReactiveGWM$_{\mathrm{base}}$ and Upshot, although the released
model barely moves the bar and Upshot takes off far more health, and it passes every strike video of an Action CFG
setting that takes off more than the game (\cref{fig:s2-judge-example}).
In Pong it passes every return video, whether the response matches the game's, as Upshot's does, or exceeds it by up
to 2.6 times.
In SF3 it mentions a health change in only 6 of the 133 judged videos in which the readout finds a loss of at least
8\,HP.

\subsection{Frame metrics}
\label{sec:s2-frames}

\Cref{tab:s2-frames} scores the SF2 strike videos with five common frame metrics, against
game videos in which the strike lands:
PSNR, SSIM~\citep{ssim} and LPIPS~\citep{lpips} compare each frame with the same frame of ten game videos,
and FVD and KVD~\citep{fvd} compare features of whole videos with those of 60 game videos, using the
Kinetics-400~\citep{kinetics} I3D network~\citep{i3d}.

\begin{table}[t]
  \caption{\textbf{Frame metrics do not track the consequence.}
    Methods whose responses run from none to beyond the game's receive similar scores, so a frame metric cannot tell
    whether a strike lands with the game's effect.
    SF2 strike videos against game video; PSNR in dB.
    Emulator row: further game videos against the ten reference videos. Gray: unreadable in over 10\% of videos.}
  \label{tab:s2-frames}
  \centering
  \footnotesize
  \setlength{\tabcolsep}{2.6pt}
  \begin{tabular}{@{}lcccccc@{}}
    \toprule
    Method & $R$ & PSNR$\uparrow$ & SSIM$\uparrow$ & LPIPS$\downarrow$ & FVD$\downarrow$ & KVD$\downarrow$ \\
    \midrule
    \textit{Emulator reference} & 0.89 & 18.24 & 0.632 & 0.225 & -- & -- \\
    \midrule
    ReactiveGWM$_{\mathrm{base}}$ & 0.19 & 12.87 & 0.329 & 0.453 & 630 & 135 \\
    \quad offense prompt & 0.06 & 11.89 & 0.269 & 0.530 & 780 & 216 \\
    \quad control prompt & 0.00 & 12.29 & 0.296 & 0.499 & 712 & 151 \\
    Vanilla & 0.31 & 12.13 & 0.279 & 0.517 & 687 & 158 \\
    ReactiveGWM$_{\mathrm{transfer}}$ & 0.00 & 12.24 & 0.287 & 0.508 & 662 & 150 \\
    SFT (25 updates) & 0.41 & 13.19 & 0.374 & 0.409 & 578 & 109 \\
    SFT & 0.57 & 13.01 & 0.369 & 0.412 & 707 & 152 \\
    \textcolor{gray}{Action CFG} & \textcolor{gray}{1.08} & \textcolor{gray}{11.92} & \textcolor{gray}{0.283}
      & \textcolor{gray}{0.524} & \textcolor{gray}{1079} & \textcolor{gray}{288} \\
    DRaFT-1 & 0.17 & 12.27 & 0.261 & 0.524 & 2007 & 958 \\
    One-step $\hat{x}_0$ & 0.21 & 12.73 & 0.302 & 0.483 & 736 & 178 \\
    \rowcolor{gray!12}Upshot & 0.75 & 12.74 & 0.322 & 0.462 & 667 & 141 \\
    \bottomrule
  \end{tabular}
\end{table}

These metrics ask how much the generated frames look like game frames:
PSNR, SSIM and LPIPS compare each frame with the same frame of a game video, and FVD and KVD compare features of
whole videos.
Their scores do not follow the response.
Methods whose responses run from 0 to 1.09 lie within 1.3\,dB of PSNR and 0.12 of SSIM of one another,
and the one clear outlier, the FVD of DRaFT-1, comes from its dot pattern rather than its response (\cref{fig:s1-texture}).
They fail for two reasons.
The consequence fills only a thin strip of the frame, the health bar, while the score is dominated by the rest:
the fighters' positions, and the texture.
The I3D features behind FVD and KVD, learned from videos of human actions, have no reason to register the length of
a health bar.
Measuring the consequence therefore needs a readout of the consequence itself, which the measure of Sec.~3 provides.

\begin{algorithm}[!t]
  \caption{Upshot post-training (Eq.~(3)).}
  \label{alg:s3-upshot}
  \begin{algorithmic}[1]
    \Require released $f_0$; adapted $f_\phi = f_0$ at the start; strike streams $\mathcal{A}_{\mathrm{st}}$ with
      the game's consequence $y$; controls $\mathcal{A}_{\mathrm{ctl}}$; region $\Omega$; anchor weight $\lambda$
    \If{reward-gradient route (SF2)}
      \For{each update}
        \For{each rollout stream $a$}
          \State sample $f_\phi$ on $a$, with gradient through the last step
          \State $\ell_a \gets$ bar-end profile against $y$, or no drop if $a \in \mathcal{A}_{\mathrm{ctl}}$
          \State $m_a \gets$ $\lVert f_\phi - f_0 \rVert^2$ outside $\Omega$ at the last step
        \EndFor
        \State update $\phi$ on $\sum_a w_a \ell_a + \lambda \operatorname{mean}_a m_a$
      \EndFor
    \Else \Comment{redraw route (SF3, Pong)}
      \State roll out $f_0$ on every stream
      \State redraw $\Omega$ in every frame from the game
      \For{each update}
        \State draw clips $x_0$ (weights $w$), a noise level and $x_t$
        \State $\ell \gets$ denoising loss toward $x_0$, focused on $\Omega$
        \State $m \gets \lVert f_\phi(x_t) - f_0(x_t) \rVert^2$ outside $\Omega$
        \State update $\phi$ on $\sum w\,(\ell + \lambda m)$
      \EndFor
    \EndIf
  \end{algorithmic}
\end{algorithm}

\section{Upshot implementation}
\label{sec:s3}

\begin{table}[t]
  \caption{\textbf{Upshot settings per game.}
    Batch: videos per update (Pong: transitions, each four context frames with their actions and one target frame).
    Video weights: strike videos first, then controls.
    $\lambda$: weight of the anchor that keeps the model unchanged outside the consequence region.}
  \label{tab:s3-hparams}
  \centering
  \begin{tabular}{@{}lccc@{}}
    \toprule
    & SF2 & SF3 & Pong \\
    \midrule
    Parameters & 162.1M & 162.1M & 4.41M \\
    LoRA rank & 64 & 64 & -- \\
    Learning rate & $10^{-4}$ & $10^{-4}$ & $10^{-4}$ \\
    Warm-up / decay & -- / -- & -- / 150 & 100 / -- \\
    Updates & 25 & 600 & 400 \\
    Batch & 4 & 4 & 32 \\
    Strike / control videos & 2 / 2 & 1 / 3 & -- \\
    Video weights & $\tfrac12, \tfrac12, 1, 1$ & 4, 2, 1, 1 & 1 \\
    Rollout model & adapted & released & released \\
    Rollout steps & 30 & 30 & 3 \\
    Rollout text guidance & 5 & 5 & -- \\
    Region weight & -- & 20 & -- \\
    Presence weight & -- & -- & 0.1 \\
    $\lambda$ & 0.2445 & 1 & 1000 \\
    \bottomrule
  \end{tabular}
\end{table}

\Cref{alg:s3-upshot} gives the two ways we minimize Eq.~(3), and \cref{tab:s3-hparams} lists the settings in each
game.
In SF2, the loss is computed on the model's own sampled videos, with the gradient passed through the last sampling
step.
In SF3 and Pong, videos sampled from the released model are corrected by redrawing the consequence region from the
game, and the model learns to denoise toward them.
All runs use AdamW (learning rate $10^{-4}$, no weight decay, gradient-norm clipping at 1).
In SF2 and SF3 we train rank-64 LoRA adapters on the attention and feed-forward layers of all 30 DiT blocks and on the
action embedders, and keep the released weights frozen; in Pong we train the whole DIAMOND denoiser.

In SF2, each update samples two strike, one hold and one retreat video from the start image of Fig.~1 with new noise,
and compares the end of the drawn health bar in each frame with the emulator's, weighting frame $t$ by $(t/100)^3$ so
that the end of the video counts most.
In SF3, the training clips are videos of ReactiveGWM$_{\mathrm{base}}$ from 40 starts, with Ibuki's health bar redrawn from the game;
the adapted model trains with the prompt ``SF3 Game.'' and samples at text guidance 1.
In Pong, the game's ball is drawn into the sampled videos after the return, and a presence term keeps the ball visible
in the model's denoised estimate.

\section{Baselines}
\label{sec:s4}

The baselines cover the three kinds of signal a post-training method can take from the game:
its videos (SFT, as PISA fine-tunes a video model on simulator renderings~\citep{pisa}),
nothing beyond the action itself (Action CFG, the action guidance that earlier interactive world models
use~\citep{vid2world,matrixgame}),
and a reward on the consequence (DRaFT-1 and One-step $\hat{x}_0$, after DRaFT~\citep{draft} and
ControlNet++~\citep{controlnetpp}).
In Pong and SF3 the same recipes are applied to that game's released model (DIAMOND in Pong), and the two
reward-gradient recipes take their reward from that game's readout.
After 25 updates, SFT responds at 0.41 in SF2 and 0.22 in SF3, and half of its Pong videos cannot be read.
No scale of Action CFG stays near the game in all three games: at $s{=}3$ and $s{=}5$ over 10\% of the videos of
one game cannot be read, and $s{=}2$, readable in all three, responds at 1.49 in Pong, where the game's response
is 1.

\section{Additional results}
\label{sec:s5}

\subsection{StatePlay}
\label{sec:s5-stateplay}

Sec.~5.2 finds the same weak response in StatePlay~\citep{stateplay}, a released SF3 world model for the same
matchup and stage that also predicts the game state.
We run its released checkpoint and code at their default settings, give it the game state of the first frame from
the emulator, and use the same 16 near starts, action streams and noise draws as for the ReactiveGWM checkpoints.
Read from the health that StatePlay itself predicts, its response is nearly the same as read from its frames
(\cref{tab:s5-stateplay}), so the weak response does not come from our readout.

\begin{table}[t]
  \caption{\textbf{StatePlay, which also predicts the game state, responds as weakly as the released ReactiveGWM
    checkpoints.} 16 near SF3 starts.
    $R$: mean health lost divided by the game's mean, 13.5\,HP.}
  \label{tab:s5-stateplay}
  \centering
  \begin{tabular}{@{}lc@{}}
    \toprule
    Model & $R$ \\
    \midrule
    StatePlay & 0.20 \\
    \quad read from its predicted health & 0.18 \\
    ReactiveGWM$_{\mathrm{base}}$ & 0.32 \\
    Vanilla & 0.20 \\
    ReactiveGWM$_{\mathrm{transfer}}$ & 0.28 \\
    \bottomrule
  \end{tabular}
\end{table}

\subsection{Whiff and hold}
\label{sec:s5-whiff}

At the new SF2 start states of Sec.~5.4, Action CFG damages no whiff or hold video at any of its three
scales, and Vanilla damages 2 of 20 whiff and 1 of 20 hold videos.
In the video and gallery, Upshot takes off the game's health when a strike lands (\cref{fig:s6-games,fig:s6-more})
and none when no strike is thrown, where Vanilla and ReactiveGWM$_{\mathrm{base}}$ drain the bar
(\cref{fig:s6-games}).

\section{Video and gallery}
\label{sec:s6}

The video and the gallery let the reader check the measure by eye.
In each of the three games, Upshot's consequence matches the game's: after a strike it takes off the game's health,
or in Pong returns the ball where the game does, and without a strike it leaves health alone (\cref{fig:s6-games}). The video on the project page plays these examples at game speed and slowed down, together with the released-model
video that the judge passes in \cref{fig:s2-judge-example} (00:43).
The page also plays every method from the same game frame with the same button presses;
\cref{fig:s6-more} shows four more strikes from it.

\newcommand{\sixrow}[3]{%
  \raisebox{-0.5\height}{\includegraphics[width=0.585\linewidth]{#1}}\hfill
  \raisebox{-0.5\height}{\includegraphics[width=#3\linewidth]{#2}}}

\begin{figure*}[p]
  \centering
  \sixrow{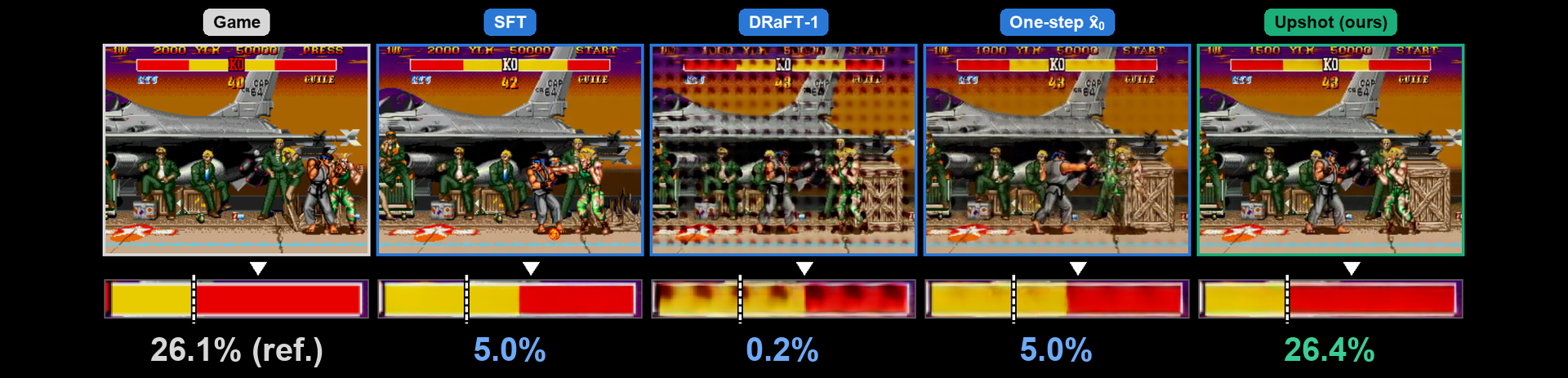}{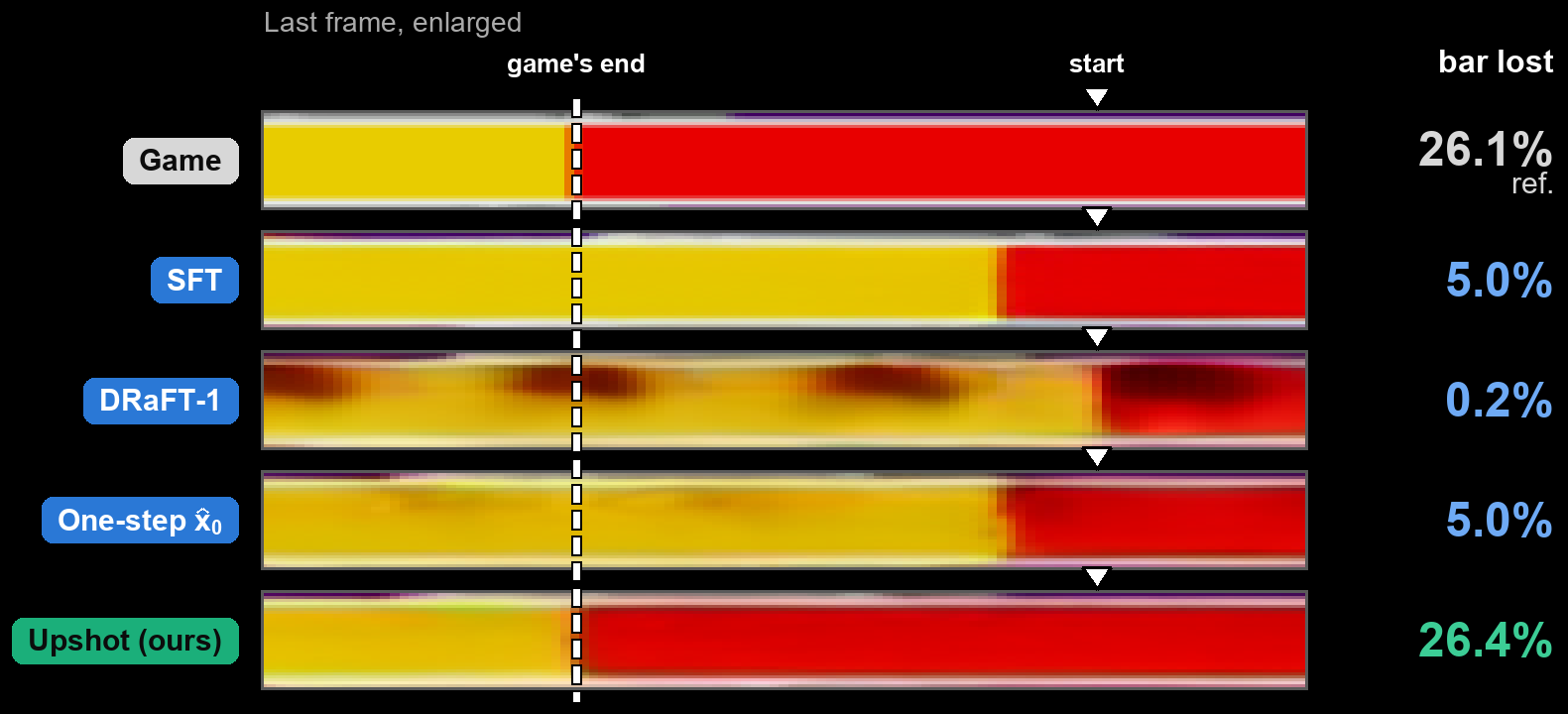}{0.405}\\[4pt]
  \sixrow{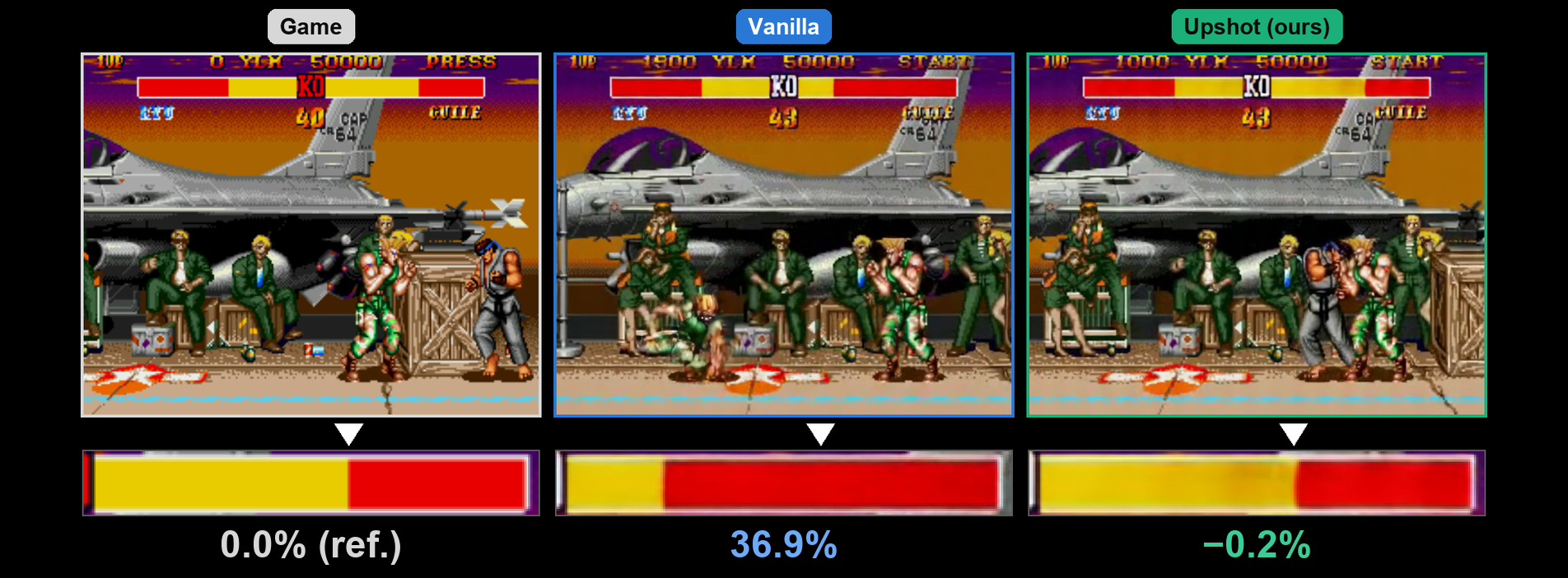}{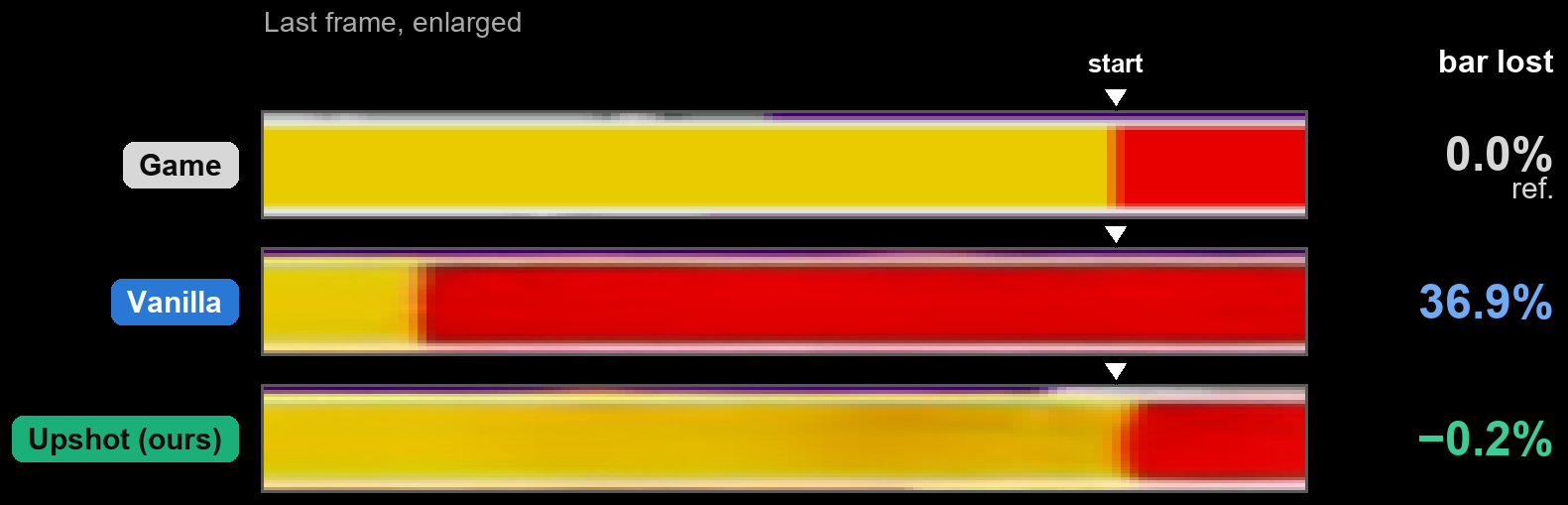}{0.405}\\[4pt]
  \sixrow{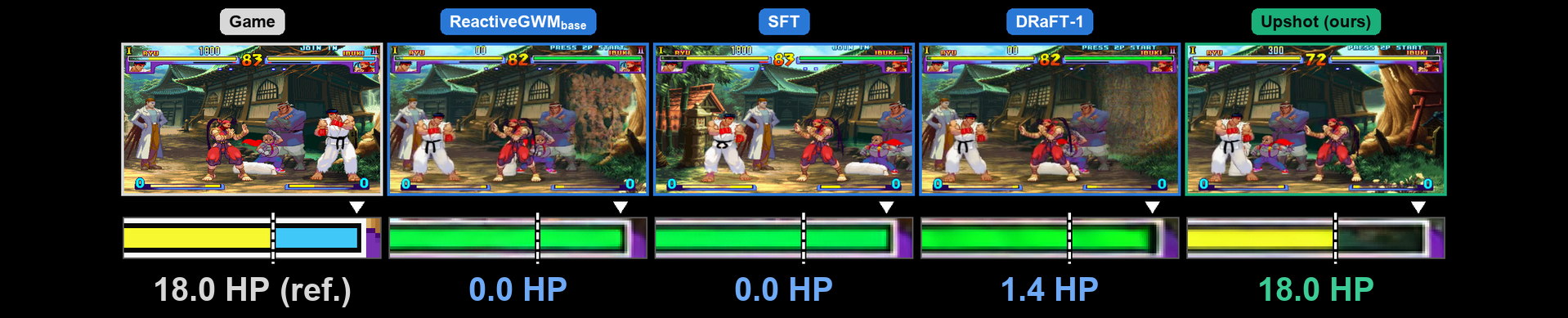}{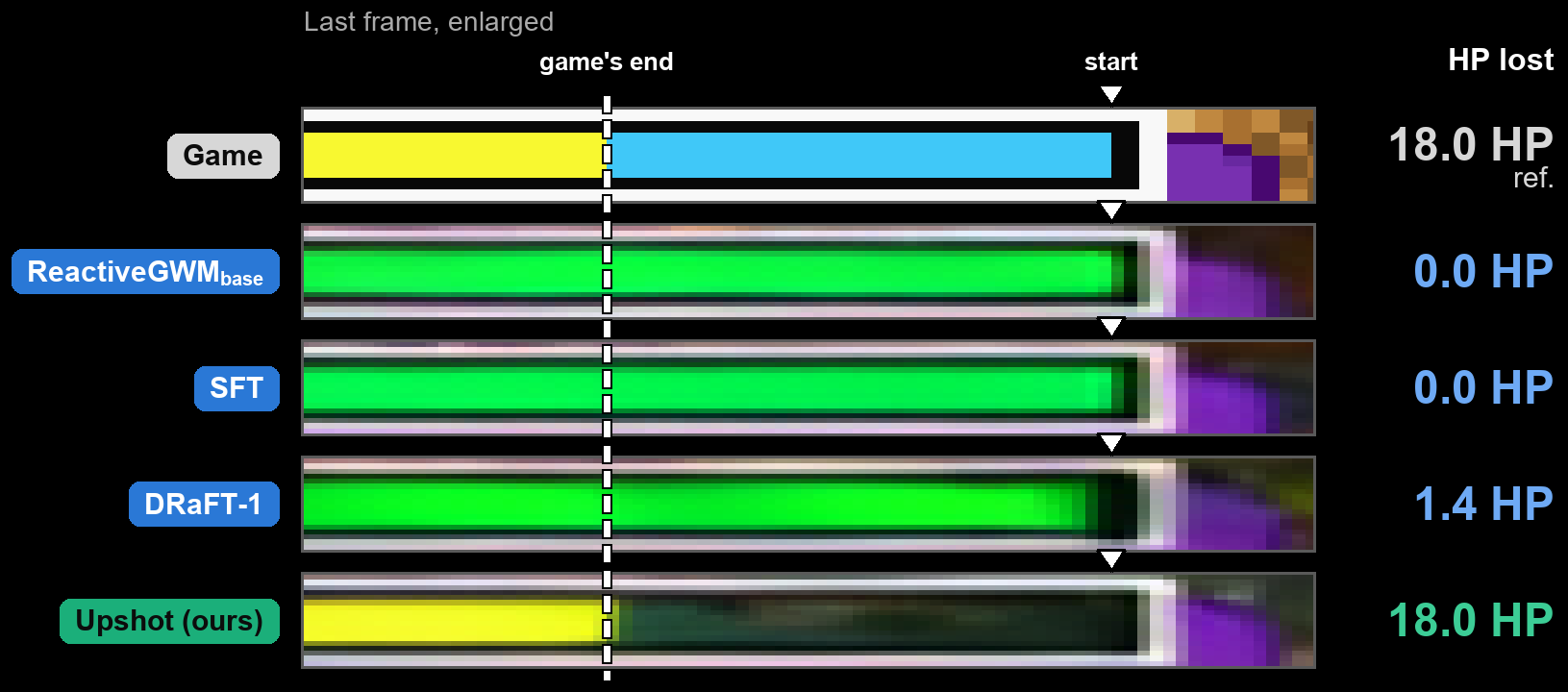}{0.405}\\[4pt]
  \sixrow{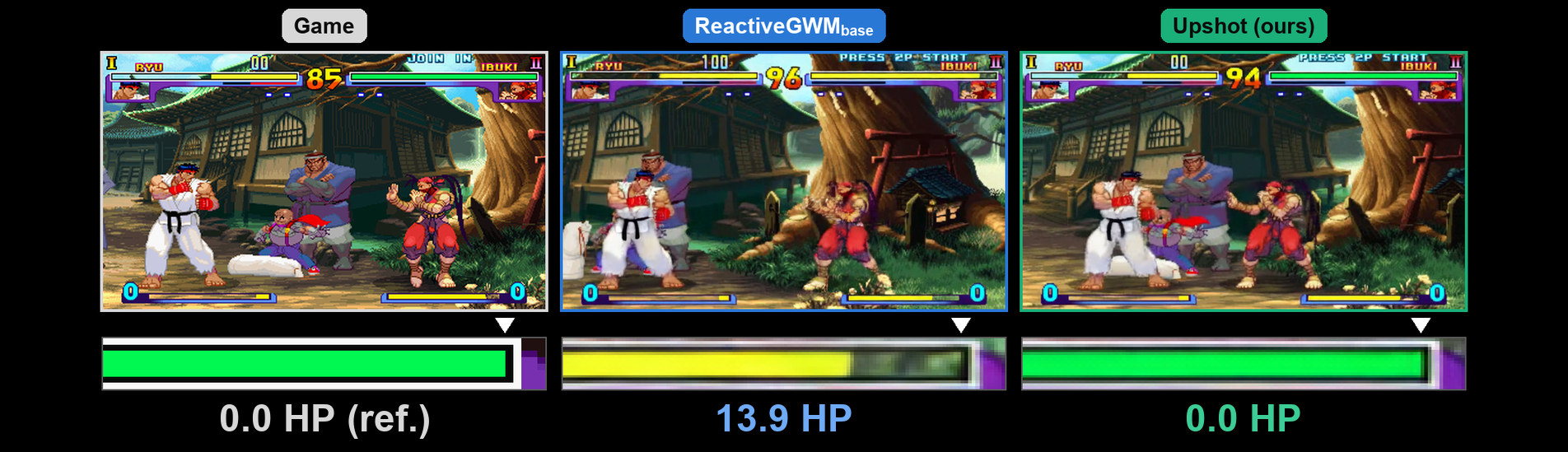}{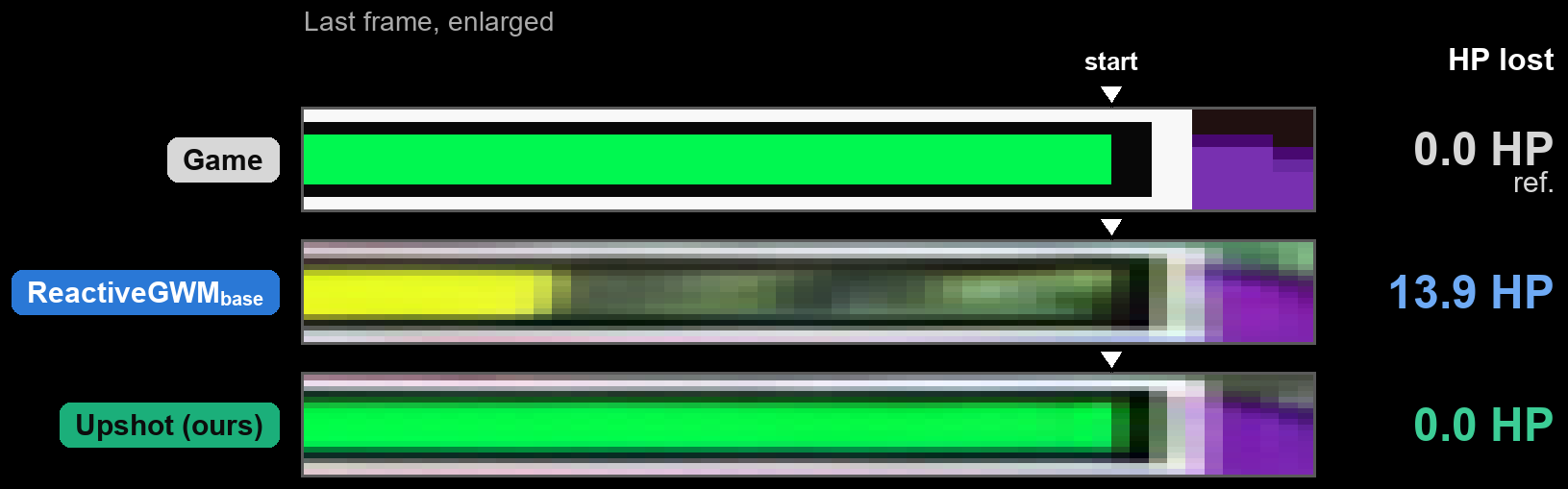}{0.405}\\[4pt]
  \sixrow{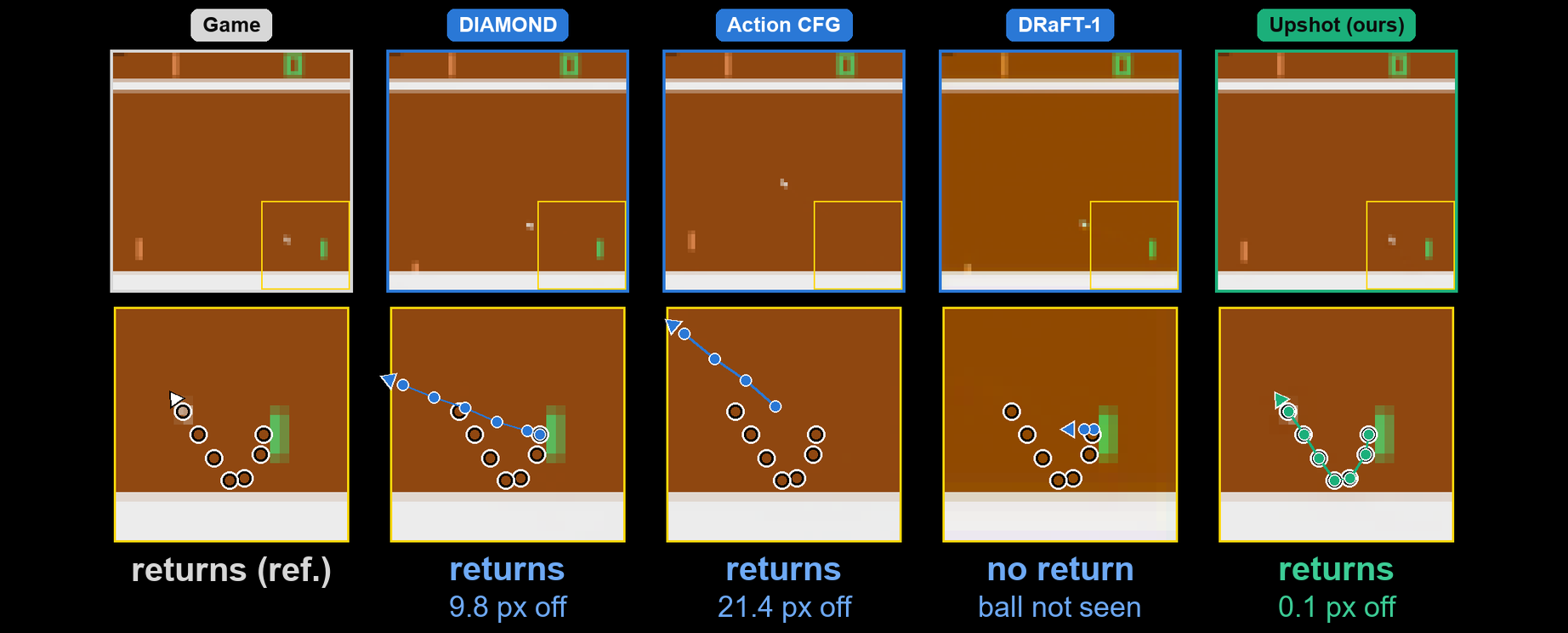}{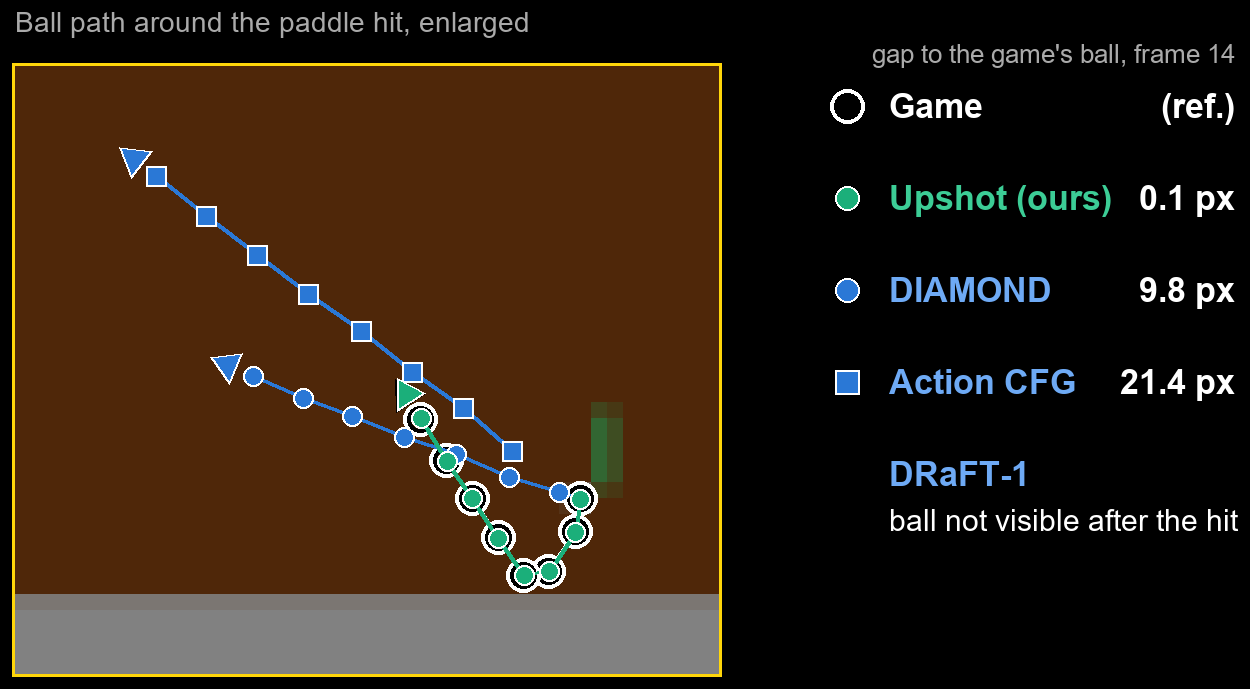}{0.330}\hspace*{0.075\linewidth}
  \caption{\textbf{In all three games Upshot ends with the game, after a strike and without one.}
    Each row shows frame 100 of every model (left) and their enlarged health bars, aligned on their starts (right;
    triangle: the bar at the first frame; dashed: where the game's bar ends), with the health lost below each panel.
    SF2, after a punch (video 00:57): the post-training baselines stop far short of the game's bar; with no punch
    (01:10): the Vanilla checkpoint drains it. The SF2 game panel starts from another state with the same health
    bars (Sec.~3.1).
    SF3, where the game starts from the same state as the models: after a strike (01:29) and with no strike (01:41);
    the emptied part of the game's bar is see-through.
    Pong (01:58): frame 14 and the ball's path around the paddle over frames 8 to 15 (hollow circles: the game's
    ball), with whether each model returns the ball and how far its ball is from the game's.}
  \label{fig:s6-games}
\end{figure*}

\begin{figure*}[p]
  \centering
  \sixrow{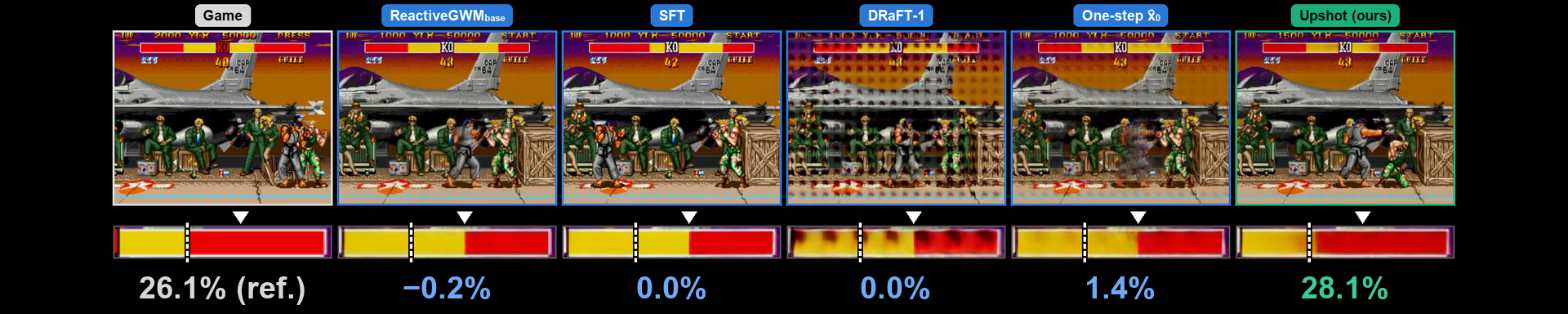}{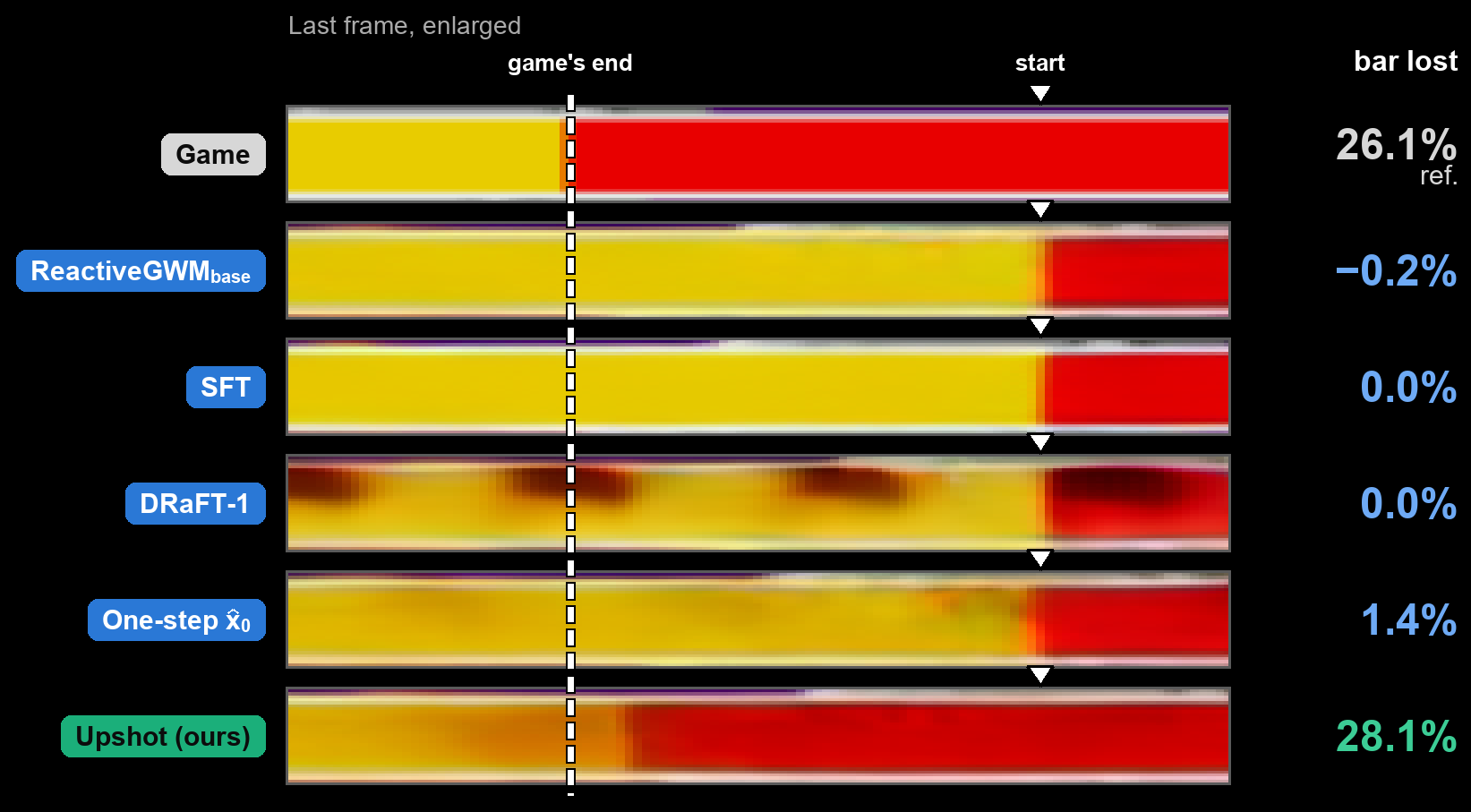}{0.405}\\[2pt]
  \sixrow{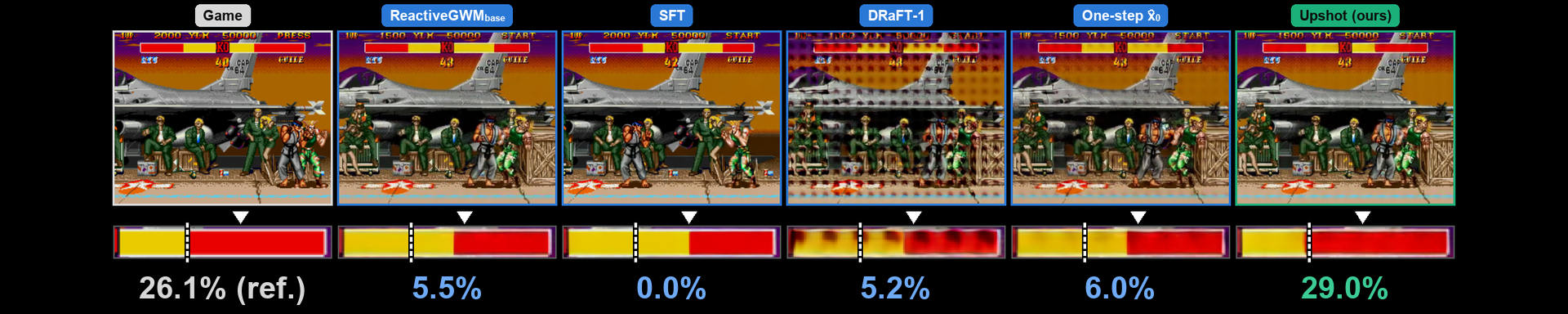}{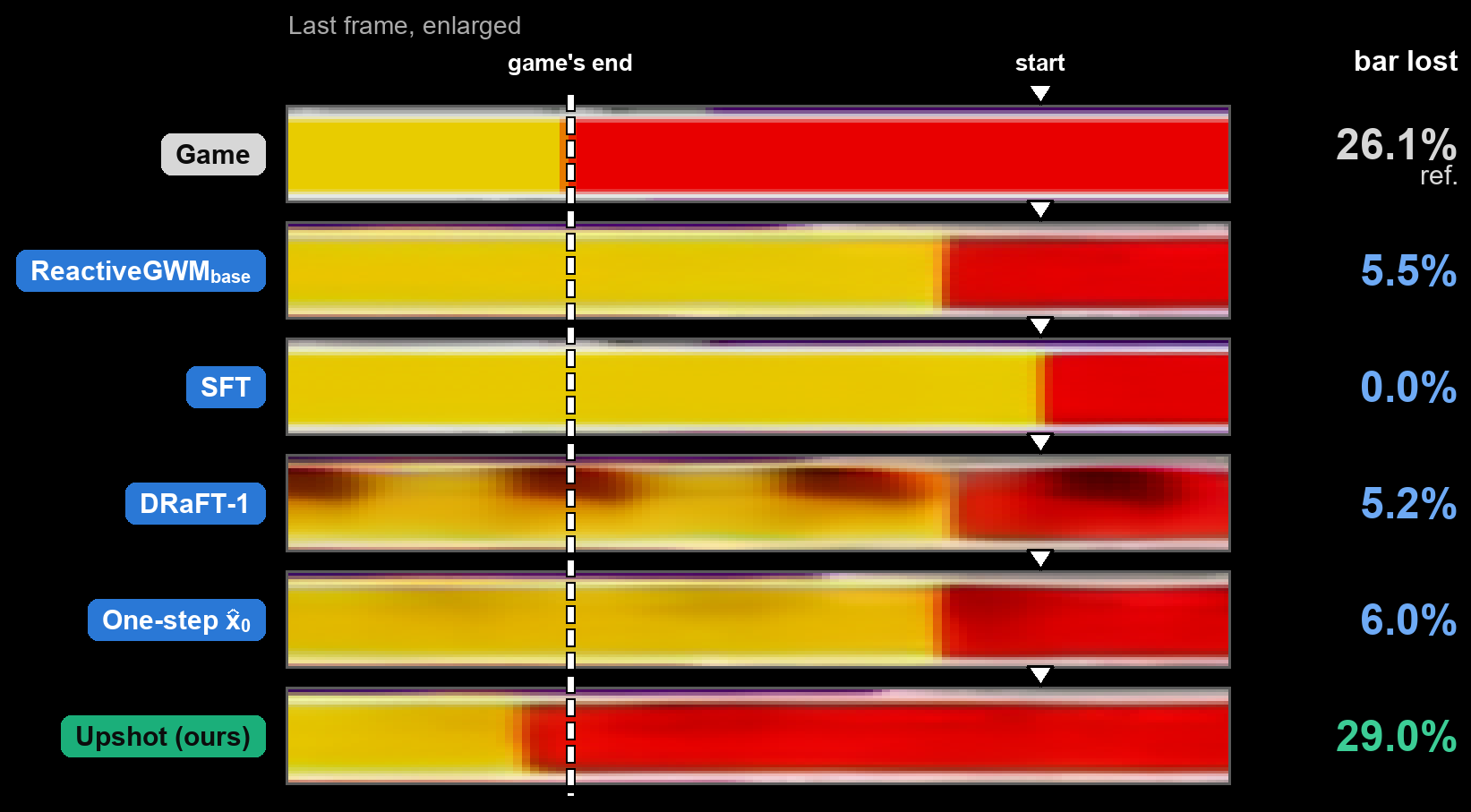}{0.405}\\[2pt]
  \sixrow{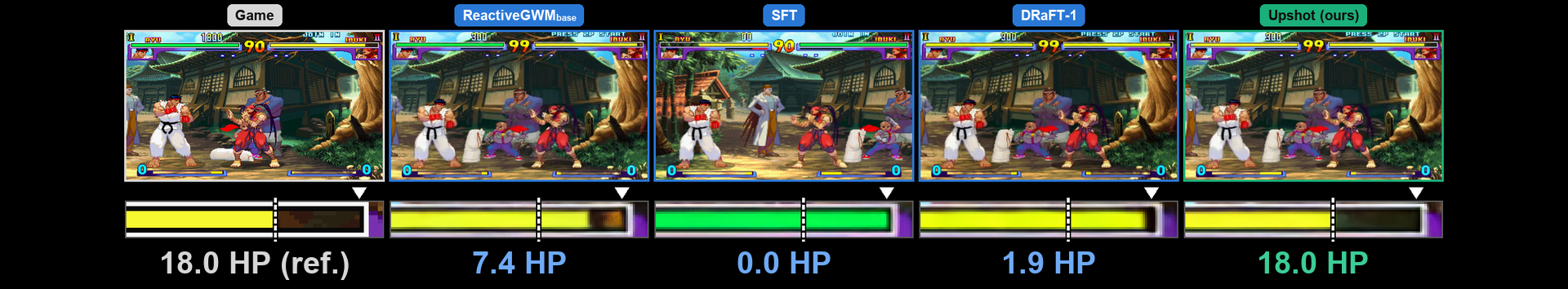}{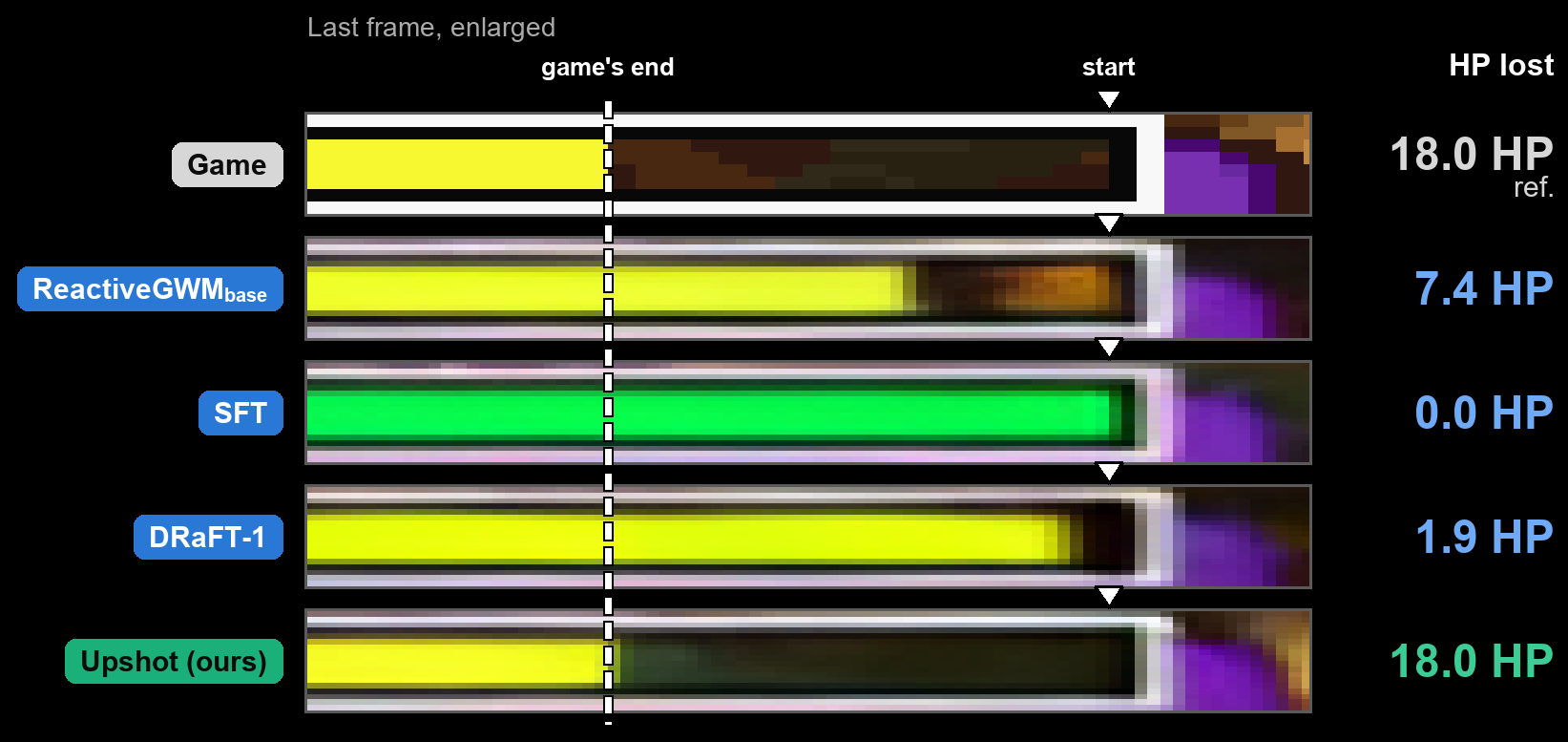}{0.405}\\[2pt]
  \sixrow{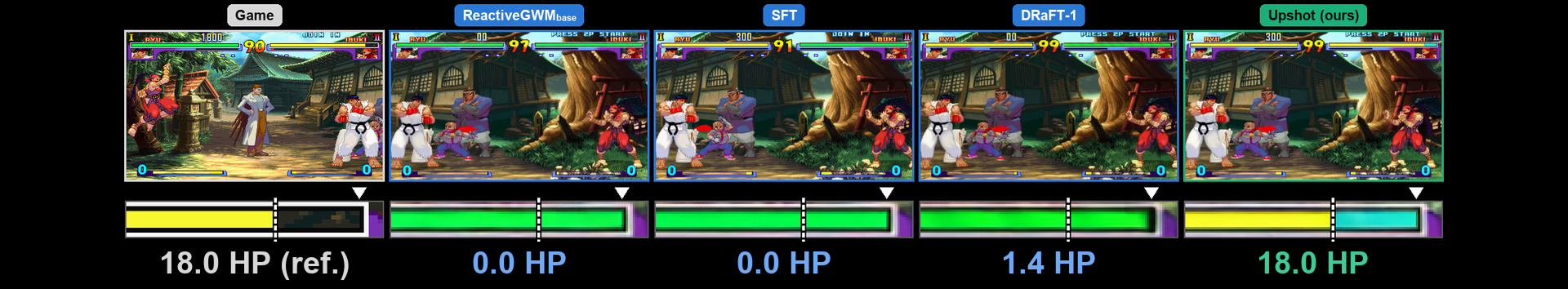}{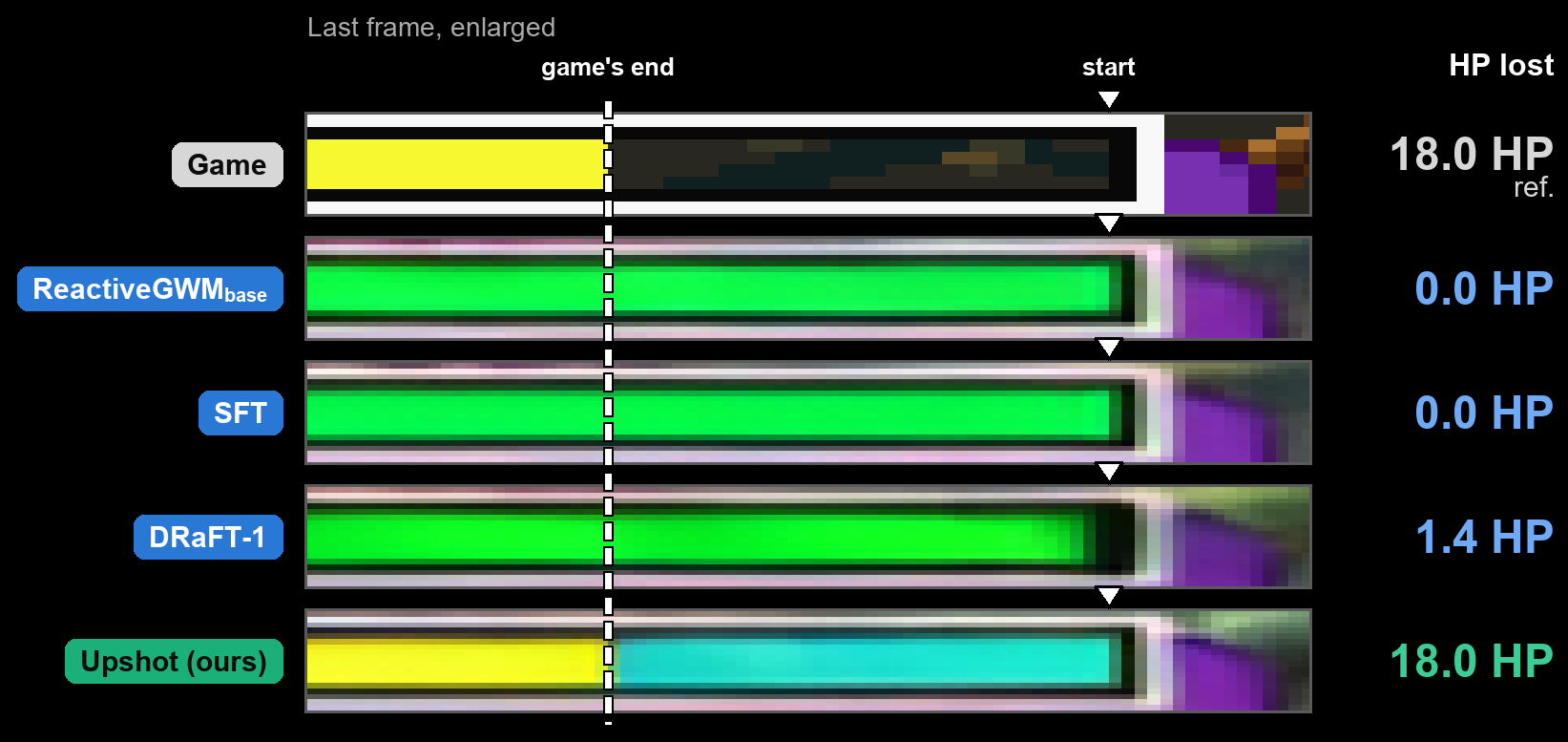}{0.405}
  \caption{\textbf{Upshot ends near the game's bar at other noise draws and starts, where every baseline stops
    short.}
    Panels as in \cref{fig:s6-games}.
    SF2 (top two rows): two further noise draws from the start of Fig.~1.
    SF3 (bottom two rows): two further near starts.}
  \label{fig:s6-more}
\end{figure*}

\section{Compute, software}
\label{sec:s7}

\paragraph{Compute.}
All experiments run on one Dell Precision 7960 workstation with an Intel Xeon w9-3495X CPU (56 cores, 112 threads),
1\,TB of DDR5-4400 memory (16 $\times$ 64\,GB) and three NVIDIA A800 40GB Active GPUs (40\,GB each), under Ubuntu
24.04 in WSL2 on Windows 11 with NVIDIA driver 596.71.

\paragraph{Software.}
ReactiveGWM (commit \texttt{2d30f7a}) and DIAMOND~\citep{diamond} (commit \texttt{5bcd159}) run with their released
code and weights in PyTorch 2.6.0~\citep{pytorch}.
SF2 runs in stable-retro~\citep{stableretro}, SF3 in MAME 0.289~\citep{mame}, Pong in the Arcade Learning
Environment~\citep{ale,gymnasium}, and Qwen3.6-27B in vLLM 0.24.0~\citep{vllm}. We use ReactiveGWM-Models by Zeqing Wang (CC BY-NC 4.0, \url{https://huggingface.co/INV-WZQ/ReactiveGWM-Models}); Street Fighter \textcopyright{} Capcom.

\FloatBarrier

{
    \small
    \bibliographystyle{ieeenat_fullname}
    \bibliography{si}
}

\end{document}